%% file: main.tex
\ifdefined\pdftexversion\pdfoutput=1\relax\fi

\documentclass[11pt]{article}

\PassOptionsToPackage{hyperfootnotes=false}{hyperref}

\usepackage[preprint]{acl}
\definecolor{darkblue}{HTML}{000099}

\usepackage{times}
\usepackage{latexsym}
\usepackage{booktabs}

\usepackage[T1]{fontenc}

\usepackage[utf8]{inputenc}

\usepackage{microtype}

\usepackage{inconsolata}

\usepackage{graphicx}
\usepackage{multicol}
\usepackage{array}

\title{TeamworkBench: A Paradigm-Agnostic Benchmark for\\Multi-Agent Collaboration in~Minecraft}
\hypersetup{pdftitle={TeamworkBench: A Paradigm-Agnostic Benchmark for Multi-Agent Collaboration in Minecraft}}

\author{
  Ziyan Jiang\textsuperscript{1}\thanks{These authors contributed equally.}\quad
  Zhixiu Zhang\textsuperscript{2}\footnotemark[1]\quad
  Ruiling Yu\textsuperscript{1}\quad
  Yunjun Gao\textsuperscript{1}\quad
  Yuren Mao\textsuperscript{1}\thanks{Corresponding author.} \\
  \textsuperscript{1}School of Software Technology, Zhejiang University \\
  \textsuperscript{2}College of Artificial Intelligence, Zhejiang University \\
  {\small\texttt{\href{mailto:ziy.jiang@zju.edu.cn}{ziy.jiang@zju.edu.cn},
    \href{mailto:zhixiu.zhang28@gmail.com}{zhixiu.zhang28@gmail.com},
    \href{mailto:yuren.mao@zju.edu.cn}{yuren.mao@zju.edu.cn}}}
}

\begin{document}
\maketitle
\begin{abstract}
Multi-agent systems employ diverse collaboration paradigms to divide work, exchange information, and coordinate decisions. Understanding when each paradigm performs well is essential for designing effective multi-agent systems. However, existing benchmarks can introduce paradigm bias by prescribing roles and workflows or covering only a narrow range of coordination demands. We introduce TeamworkBench, a paradigm-neutral benchmark and extensible framework comprising 50 Minecraft construction tasks across five building families and ten difficulty levels. TeamworkBench allows teams to freely organize their collaboration under common evaluation conditions and assesses construction quality separately from resource efficiency. We evaluate ten paradigms across three language models and six tasks. Depending on the model, 36 to 44 of the 45 paradigm pairs reverse their relative rankings across tasks. On one task, teams using the same model achieve identical quality scores at nearly threefold differences in inference cost. These findings highlight the importance of diverse task demands and independent resource evaluation in comparing collaboration paradigms.
\end{abstract}

\section{Introduction}
Multi-agent collaboration enables autonomous agents to tackle complex tasks by dividing work, sharing information, and coordinating their actions, which can improve task-solving performance \citep{du2024debate,qian2024chatdev}.
The extent of this improvement is influenced by the choice of a collaboration paradigm, which specifies how agents are organized and how they interact \citep{li2024sparse,shen2025propagation}.
Teams can lose these gains when agents misunderstand one another or fail to verify their work \citep{cemri2025why}.
Therefore, benchmarks that systematically evaluate collaboration paradigms are important for the analysis and development of multi-agent collaboration.

\suppressfloats[t]
\begin{figure}[!t]
  \centering
  \includegraphics[width=\columnwidth]{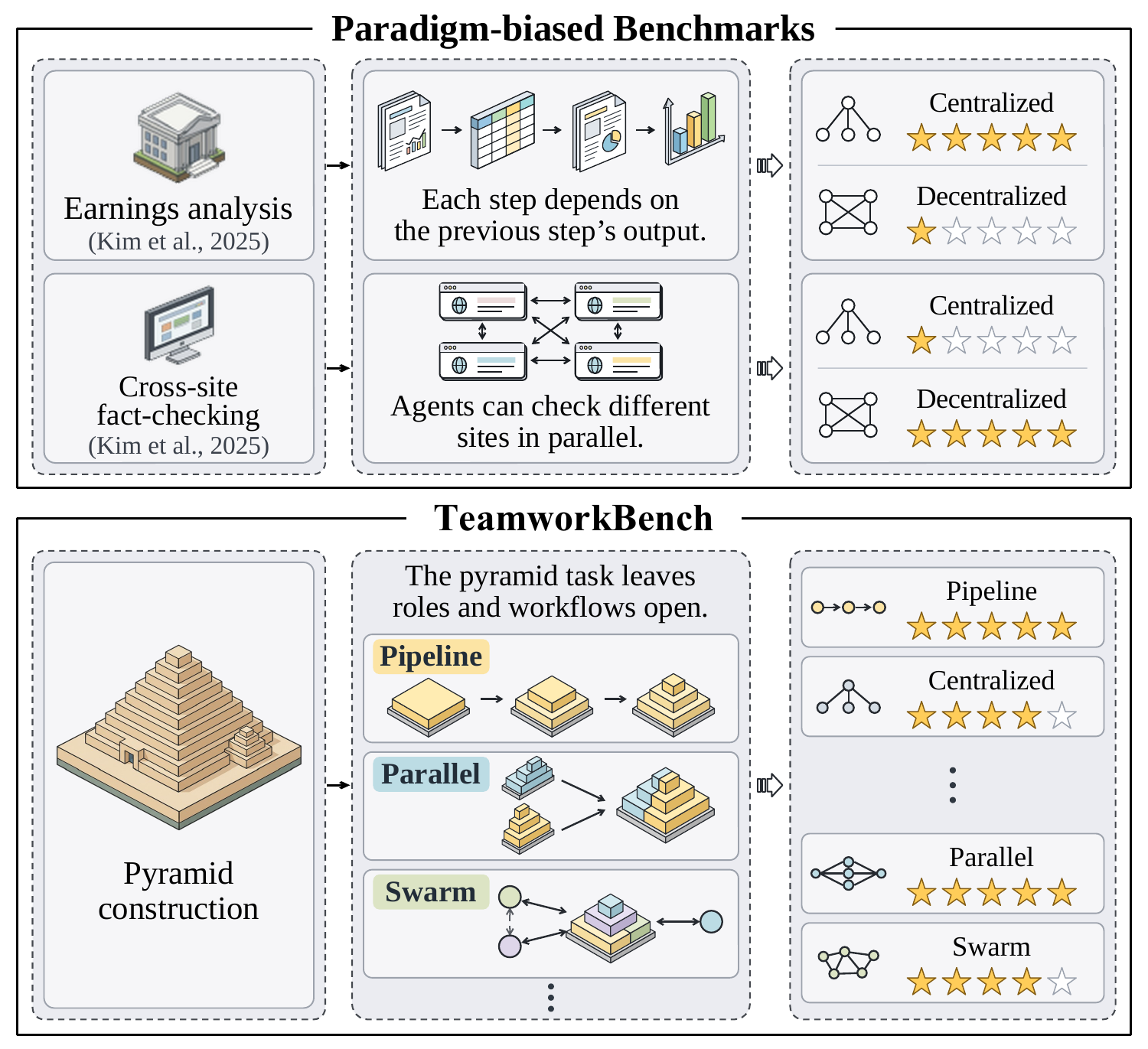}
  \caption{Paradigm bias in existing benchmarks and the flexibility of TeamworkBench. Stars are illustrative.}
  \label{fig:teamworkbench-motivation}
\end{figure}

Existing benchmarks evaluate multi-agent collaboration on three broad types of tasks.
First, symbolic and textual problem solving includes coding, reasoning, and consensus building \citep{chen2024agentverse,qian2025macnet,kaesberg2025voting}.
Second, tool-assisted knowledge work involves the use of external tools for scientific research, financial analysis, and web browsing \citep{zhu2025multiagentbench,kim2025scaling,zhong2026agentwebbench,mo2026hintnavigator}.
Third, embodied tasks require agents to interact with a shared environment to achieve a common goal, as in Minecraft \citep{dong2024villageragent,zhu2025multiagentbench,long2024teamcraft}.

Despite this diversity, existing benchmarks can be paradigm-biased, 
which means that they systematically favor certain collaboration paradigms over others.
Such bias can arise in two ways.
First, their task setups may encode a particular coordination structure and leave little room for alternative paradigms.
For example, assigning one player to describe a structure and another to build it fixes the division of labor before collaboration begins \citep{narayanchen2019minecraft}.
Second, even when agents organize their own work, task requirements may favor a particular paradigm (Figure~\ref{fig:teamworkbench-motivation}, top).
For example, the relative performance of coordination architectures varies with the extent to which subtasks can proceed in parallel \citep{kim2025scaling,li2026opendgo}.
Moreover, differences in evaluation conditions, such as environments and tools, can undermine the fairness of comparisons across collaboration paradigms.
Consequently, benchmark results may reflect how well a paradigm fits the task design rather than its general collaboration ability.
This makes it difficult to assess the relative strengths and weaknesses of different collaboration paradigms.

\begin{figure*}[!t]
  \centering
  \includegraphics[width=\textwidth]{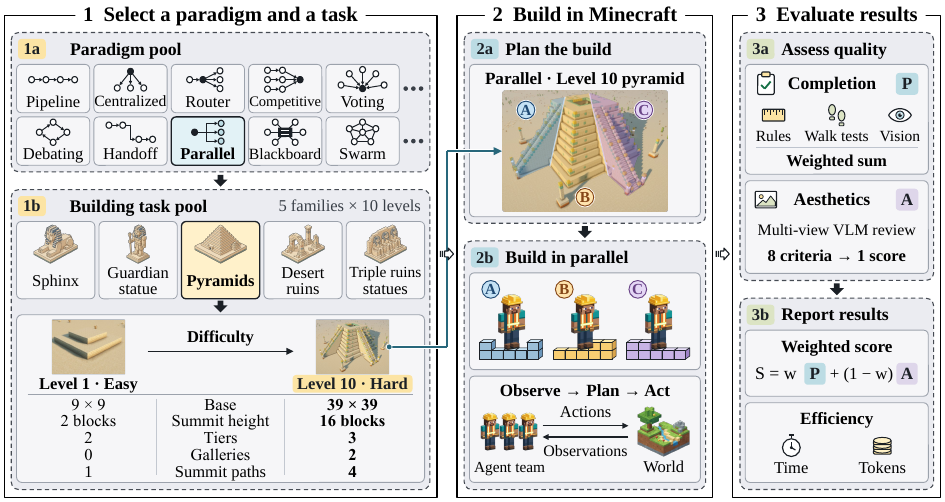}
  \caption{TeamworkBench with the Parallel paradigm on an L10 pyramid. The builds are schematic.}
  \label{fig:teamworkbench-workflow}
\end{figure*}

To address these limitations, we introduce TeamworkBench, a paradigm-neutral benchmark and extensible framework for multi-agent collaboration in Minecraft (Figure~\ref{fig:teamworkbench-workflow}).
We choose Minecraft because it provides a shared, interactive environment in which agents can freely explore different ways of collaborating \citep{fan2022minedojo,white2025minecollab}. 
Specifically, TeamworkBench has three core features:
(1) \textbf{Freedom to choose roles and workflows.}
Our tasks specify target structures and task constraints while leaving agent roles, workflows, and interaction patterns unspecified \mbox{(Figure~\ref{fig:teamworkbench-motivation}, bottom)}.
Each paradigm can therefore specify its own division of labor and communication protocol.
(2) \textbf{Diverse construction tasks.}
TeamworkBench comprises 50 tasks across five building families, each with ten difficulty levels.
This range lets us examine whether a paradigm retains its advantage across building types and difficulty levels.
(3) \textbf{Extensible evaluation framework.}
TeamworkBench separates the implementation of collaboration paradigms from the execution of construction tasks. 
Researchers can introduce new paradigms while keeping the tasks, tools, and evaluation criteria fixed.

We evaluate ten collaboration paradigms across three models and six tasks. All ten paradigms complete at least one construction workflow. Even at matched difficulty, their relative advantages can reverse. On GLM-5.4, Router outperforms Centralized by 15.20 points on Guardian Statue but trails it by 19.87 points on Statue Ensemble. This reversal illustrates how TeamworkBench reveals the strengths of different paradigms that a narrow selection of tasks could obscure.

\section{Related Work}

Collaboration paradigms differ in how agents divide work, exchange information, and make decisions \citep{li2023camel,guo2024survey,hong2024metagpt,qian2025macnet}.
To compare paradigms, researchers often vary one of these mechanisms while holding the task fixed \citep{smit2024mad,becker2025mallm}.
According to task type, we group prior work into three categories.

\noindent\textbf{Symbolic and textual problem solving.}
In these tasks, agents reason over text or symbolic inputs to produce a joint solution, such as an answer to a question, a program, or a sorted sequence.
Benchmarks in this setting focus on two aspects of collaboration: collective decision-making and information integration.
One line of work examines how agents select a solution from competing answers or programs \citep{islam2024mapcoder,zhao2024electoral}.
Another examines how agents communicate to integrate information distributed across the team \citep{yang2026sorting,zhang2026silo}.
In multi-agent debate, \citet{kaesberg2025voting} find that voting performs better on reasoning questions, whereas consensus performs better on knowledge questions.
Since different tasks favor different collaboration paradigms, the composition of a benchmark can influence their relative rankings.
Moreover, when information is distributed across agents, the need for information exchange may constrain how agents collaborate, limiting the range of applicable paradigms.

\noindent\textbf{Tool-assisted knowledge work.}
In tool-assisted knowledge work, agents use external tools to collect, analyze, and synthesize information to accomplish a shared objective, such as financial analysis or scientific research \citep{xiao2024trading,liu2026deepdiver}.
Holding the task fixed allows researchers to examine how team performance depends on the way agents gather information, share evidence, and organize communication \citep{won2026findra,zhong2026agentwebbench,zhu2025multiagentbench}.
Across tasks, the question becomes whether a paradigm retains its advantage as coordination demands change \citep{kim2025scaling,li2026opendgo}.
For example, \citet{kim2025scaling} find that centralized teams outperform decentralized teams on Finance Agent, whereas the opposite holds on BrowseComp-Plus.
This reversal raises a question about what drives the relative advantage of different paradigms.
Although subtask dependencies may favor different coordination strategies, the two benchmarks also differ in tools and domain knowledge.
These differences make it difficult to attribute the reversal to coordination demands alone.

\noindent\textbf{Embodied tasks.}
Embodied tasks ask agents to observe a shared environment and coordinate their actions to achieve a common goal \citep{sun2025collab}.
Early Minecraft studies assigned fixed roles to an Architect and a Builder \citep{narayanchen2019minecraft,jayannavar2020learning,chaturvedi2024nebula}.
More recent studies have extended this setting to allow multiple agents to modify the environment, placing greater emphasis on coordinating interdependent actions \citep{dong2024villageragent,chai2025causalmace,yi2026ticking,jian2026gated}.
However, comparisons across collaboration paradigms may still be confounded by differences in evaluation conditions.
In TeamCraft \citep{long2024teamcraft}, centralized and decentralized agents differ in both decision-making authority and access to information, making it difficult to isolate the effect of the coordination strategy itself.

Across these three settings, two sources of paradigm bias can limit comparisons.
First, benchmarks that prescribe roles or communication patterns can exclude alternative paradigms before evaluation begins \citep{narayanchen2019minecraft,zhong2026agentwebbench}.
Second, even when teams organize themselves, the choice of tasks can favor particular decision rules or ways of dividing work \citep{kaesberg2025voting,kim2025scaling}.
An aggregate ranking can therefore obscure when one paradigm has an advantage over another.
TeamworkBench leaves roles and workflows open and compares the same paradigms across different building families and difficulty levels.

\section{TeamworkBench}

To address paradigm bias, we introduce TeamworkBench (Figure~\ref{fig:teamworkbench-workflow}).
We vary coordination demands across tasks while leaving agent roles and workflows unspecified (Section~\ref{sec:tasks}).
For each task, we standardize execution conditions and scoring criteria across paradigms (Section~\ref{sec:evaluation}).

\subsection{Paradigm-Neutral Task Design}
\label{sec:tasks}

We mitigate task bias at two levels. For individual tasks, we leave agent roles and workflows unspecified to avoid imposing a particular coordination structure \citep{chen2026macbench}. Across tasks, we vary coordination demands to reduce the risk of systematically favoring particular collaboration paradigms. Moreover, each building family includes ten difficulty levels to compare current paradigms and track future progress.

\noindent\textbf{Task specification.}
Each team receives the same natural language description of the site boundaries and the structural and functional requirements \citep[cf.][]{wei2025mineanybuild}.
Since the specification defines only what the team must build and the constraints it must satisfy, each paradigm is free to determine how the team divides the work and schedules construction.

\noindent\textbf{Task families.}
TeamworkBench includes five building families: \textit{Statue Ensemble}, \textit{Guardian Statue}, \textit{Pyramid}, \textit{Sphinx}, and \textit{Desert Ruins}.
We select these families to vary the coordination demands of construction tasks.
In \textit{Statue Ensemble}, agents can build individual statues in parallel on separate plots, whereas \textit{Guardian Statue} requires agents to align different parts of a single figure.
At higher difficulty levels, \textit{Pyramid} and \textit{Sphinx} require teams to integrate access routes into the overall structure.
\textit{Desert Ruins} gives teams greater freedom to develop a shared design through their choice of shapes, materials, and layout.
By varying coordination demands within the same construction domain, we can examine whether a paradigm's advantage persists across tasks without introducing differences in domain knowledge or tool availability.

\noindent\textbf{Difficulty levels.}
Each family has ten difficulty levels (L1--L10), yielding 50 tasks in total (Appendix~\ref{app:catalog}).
At lower and intermediate levels, we design tasks so that teams can complete them using a range of existing collaboration paradigms.
This allows us to compare construction quality and resource use across teams on the same tasks.
At higher levels, we introduce larger builds or more demanding structural and functional requirements.
These tasks are designed to challenge current paradigms and leave room for future paradigms to demonstrate improvements.
As shown in Figure~\ref{fig:teamworkbench-workflow}(1b), the L1 pyramid has two solid tiers and one route to the top, whereas the L10 pyramid has two galleries and four routes that first meet at the summit.

\subsection{Fair Evaluation Across Paradigms}
\label{sec:evaluation}
For a given task, all teams start from the same site conditions and use the same underlying agent implementation and construction tools.
Each paradigm determines team size, roles, and which tools each role may use.
We apply the same scoring rules to every team and report resource use separately from construction quality.

\input{experiment-rows}
\begin{table*}[!t]
  \centering
  \small
  \renewcommand{\arraystretch}{1.17}
  \setlength{\tabcolsep}{1pt}
  \begin{tabular*}{\textwidth}{@{\extracolsep{\fill}}lcrrrr@{\hspace{9pt}}rrrr@{\hspace{9pt}}rrrr@{}}
    \toprule
    & & \multicolumn{4}{c}{\textbf{DeepSeek}} & \multicolumn{4}{c}{\textbf{GLM-5.4}} & \multicolumn{4}{c}{\textbf{Qwen4-Max}} \\
    \cmidrule(lr){3-6}\cmidrule(lr){7-10}\cmidrule(lr){11-14}
    \textbf{Paradigm} & \textbf{Agents}
    & $S$\,$\uparrow$ & Min.\,$\downarrow$ & Tok.\,$\downarrow$ & VPTP\,$\uparrow$
    & $S$\,$\uparrow$ & Min.\,$\downarrow$ & Tok.\,$\downarrow$ & VPTP\,$\uparrow$
    & $S$\,$\uparrow$ & Min.\,$\downarrow$ & Tok.\,$\downarrow$ & VPTP\,$\uparrow$ \\
    \midrule
    \ExperimentRows
    \bottomrule
  \end{tabular*}
  \caption{Six-task means for quality ($S$), minutes, tokens (millions), and points per yuan (VPTP). Bold marks the best result and underlining the second best.}
  \label{tab:full-results}
\end{table*}

\subsubsection{Evaluation Framework}
\label{sec:framework}

To keep execution conditions consistent across paradigms, we separate paradigm-specific coordination strategies from shared agent capabilities and collaboration mechanisms.
This separation is implemented through a three-layer framework.

\noindent\textbf{Agent layer.}
Each agent follows the same execution loop (Figure~\ref{fig:teamworkbench-workflow}(2b)).
It observes the site, updates its plan, and selects a construction action.
The framework executes the action, checks how the world changed, and returns feedback to the agent.
The agent uses this feedback to plan its next action or recover from a failed attempt \citep{yao2023react}.

\noindent\textbf{Collaboration layer.}
This layer lets agents exchange messages and delegate tasks.
It maintains a shared record of who is responsible for each task and how far the work has progressed.
It also manages access to construction regions to prevent conflicting changes.

\noindent\textbf{Paradigm construction layer.}
To implement a paradigm, researchers specify agent roles, communication links, and rules for assigning tasks and determining when they are complete.
For example, in the Centralized paradigm, a leader assigns tasks to other agents.
Under a different paradigm, agents can use the same messaging system to negotiate how to divide the work.
Researchers can thus introduce new paradigms without modifying the agent or collaboration layer.

\subsubsection{Evaluation Metrics}

We assess construction quality based on the finished structure, applying the same task-specific criteria and scoring weights regardless of how agents organize their work.
We evaluate each collaboration paradigm in terms of construction quality and resource efficiency.
Teams can produce builds of similar quality while using different amounts of time and computation \citep{kapoor2024agents,wang2025agentdropout}.
We therefore score the finished build separately from the resources used to construct it.

\noindent\textbf{Construction quality.}
A build can meet all task requirements yet lack visual coherence.
We therefore score task completion $P$ and aesthetics $A$ separately on a scale from 0 to 100 (Figure~\ref{fig:teamworkbench-workflow}(3a)).

\textit{Completion.}
To distinguish partial progress from complete failure, we score each of the task's $n$ criteria separately.
Programmatic checks verify dimensions, materials, and structural support \citep[cf.][]{lee2026mineceraft}.
An agent walks the required routes to test accessibility.
A vision-language model judges visual requirements, such as whether a statue depicts a recognizable guardian.
For criterion $i$, let $p_i$ denote its point value and $r_i \in [0,1]$ the fraction earned.
Most criteria are binary.
Selected criteria for open-ended tasks allow partial credit in increments of 0.25.
The completion score is
\begin{equation}
  P = \sum_{i=1}^{n} p_i r_i, \qquad \sum_{i=1}^{n} p_i = 100.
\end{equation}

\textit{Aesthetics.}
To assess how the individual parts fit together visually, a vision-language model examines screenshots of the entire build \citep{cai2025creative}.
It records observations along eight dimensions, including composition, craftsmanship, and originality, and uses them to assign a single holistic score $A$.

\textit{Overall score.}
We give aesthetics more weight as the team gains more design freedom.
Strictly specified tasks fix the geometry and materials, partially specified tasks leave some design choices to the team, and open-ended tasks let the team choose the overall form.
We combine the two scores as
\begin{equation}
  S = wP + (1-w)A,
\end{equation}
where the completion weight $w$ depends on the task's design freedom.
\begin{equation}
  w = \left\{
  \begin{array}{ll}
    0.85 & \mbox{for strictly specified tasks,} \\
    0.70 & \mbox{for partially specified tasks,} \\
    0.50 & \mbox{for open-ended tasks.}
  \end{array}
  \right.
\end{equation}

\noindent\textbf{Resource efficiency.}
Agents can work in parallel, so a team may finish sooner while using more tokens overall.
We therefore report time and token usage separately (Figure~\ref{fig:teamworkbench-workflow}(3b)).
We also relate inference cost to construction quality.

\textit{Time and token usage.}
We record elapsed construction time once per run and sum input and output tokens across all construction agents.

\textit{Cost efficiency.}
Token prices vary across models, so the same token count can imply different costs.
We estimate inference cost $C$ in Chinese yuan from logged token usage and model-specific prices, accounting for cache usage where available.
Value per Token Price (VPTP) measures quality points per yuan spent on inference. For runs with $C>0$, we compute
\begin{equation}
  \mathrm{VPTP} = \frac{S}{C}.
\end{equation}
We average these ratios across tasks.

\section{Experiments}
\label{sec:experiments}

Our experiments examine when a collaboration paradigm performs well and what resources it requires to do so.
We evaluated ten paradigms with three language models on six Minecraft tasks.
Starting from the overall results in Table~\ref{tab:full-results}, we examine which workflows the benchmark accommodates, whether their advantages persist across tasks, and how completion changes with difficulty.
We then compare the time and cost of achieving similar quality.

\subsection{Experimental Setup}
\label{sec:setup}

\noindent\textbf{Tasks.}
We selected six tasks across all five building families and four difficulty levels to examine how performance varies with coordination demands and task difficulty.
Guardian Statue and Statue Ensemble share the same difficulty level and scoring weights but differ in how easily agents can divide the work.
Stepped Pyramid and Courtyard Pyramid let us compare two difficulty levels within one building family.
Accessible Sphinx and Abstract Sculpture extend the evaluation to spatial integration and open-ended design, respectively.
Table~\ref{tab:benchmark-tasks} in Appendix~\ref{app:protocol} lists the requirements for each task.

\begin{figure*}[!t]
  \centering
  \includegraphics[width=\textwidth]{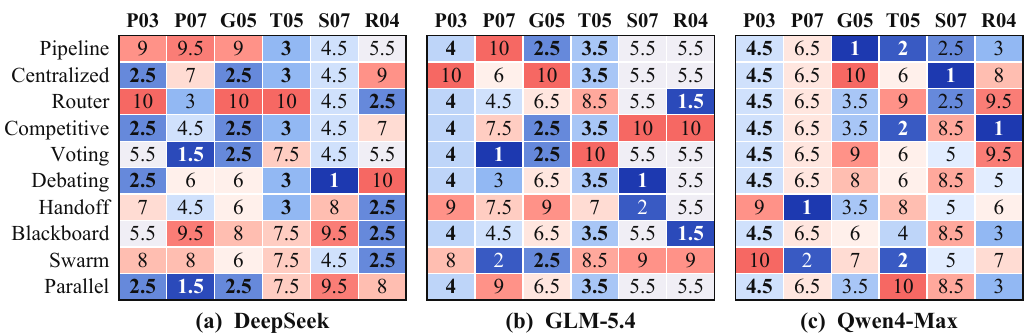}
  \caption{Ranks by overall score ($S$) for each task and model. Blue indicates higher ranks and red lower ranks. Bold marks the best rank in each column. Tied paradigms share their average rank.}
  \label{fig:task-ranks}
\end{figure*}

\noindent\textbf{Collaboration paradigms.}
The ten paradigms cover sequential execution, parallel construction, centralized delegation, and collective decision making.
For example, Pipeline assigns design, construction, and inspection to three agents in sequence \citep[cf.][]{qian2024chatdev}, whereas Parallel lets three builders work concurrently under a coordinator.
As Figure~\ref{fig:teamworkbench-workflow} shows, all ten paradigms share the same agent and collaboration layers while retaining their own roles and workflows.
Table~\ref{tab:teams} in Appendix~\ref{app:protocol} lists the team composition for each paradigm.

\noindent\textbf{Models and protocol.}
To compare paradigms fairly, we held construction conditions and scoring criteria fixed for each model and task.
Teams shared the same terrain, site boundaries, task constraints, and 30-minute time limit.
On S07 and P07, we used block budgets to discourage oversized builds that could time out. Block count was not a scoring criterion.
Each team used a single model throughout construction, with reasoning effort set to \texttt{high} for DeepSeek-flash-1014 and \texttt{low} for GLM-5.4 and Qwen4-Max.
Because reasoning settings and token prices varied across models, we compared resource efficiency within each model.
Appendix~\ref{app:protocol} details the timing and judging procedures.

\noindent\textbf{Evaluation protocol.}
A team could meet every construction requirement without formally completing its workflow.
For example, eight of the 58 runs that timed out met all requirements.
A workflow counted as complete when the team signed off on a nonempty build within the time limit and the runner recorded it as \texttt{completed}.
We scored the final structure regardless of workflow status.
Table~\ref{tab:full-results} summarizes all 180 runs, one per combination of model, paradigm, and task.
It reports mean quality, construction time, tokens used by construction agents, and quality points per yuan across the six tasks.
Together, these measures show whether a team can complete its workflow, how well it builds, and what resources it requires.

\subsection{Compatibility with Diverse Collaboration Paradigms}
\label{sec:compatibility}

All ten paradigms completed the construction workflow on at least one task.
Of the 30 combinations of model and paradigm, 27 completed at least one workflow.
As Table~\ref{tab:teams} illustrates, these teams used strategies ranging from sequential execution to centralized delegation and collective decision making.
TeamworkBench thus accommodated teams of three to eight agents with diverse workflows.

Different collaboration strategies also achieved comparable results on the same task.
On Statue Ensemble, Pipeline separated design, construction, and inspection into successive stages, Centralized assigned work through a leader, and Swarm let individual builders design their own parts.
With DeepSeek, all three teams met every construction requirement and scored above 90 in overall quality.

TeamworkBench mitigates one source of paradigm bias by leaving roles and workflows unspecified.
Requiring separate designers and builders would prevent Swarm's builders from designing their own parts.
Specifying only the goal and constraints lets teams retain their own coordination strategies under common scoring criteria.

\begin{figure*}[!t]
  \centering
  \includegraphics[width=\textwidth]{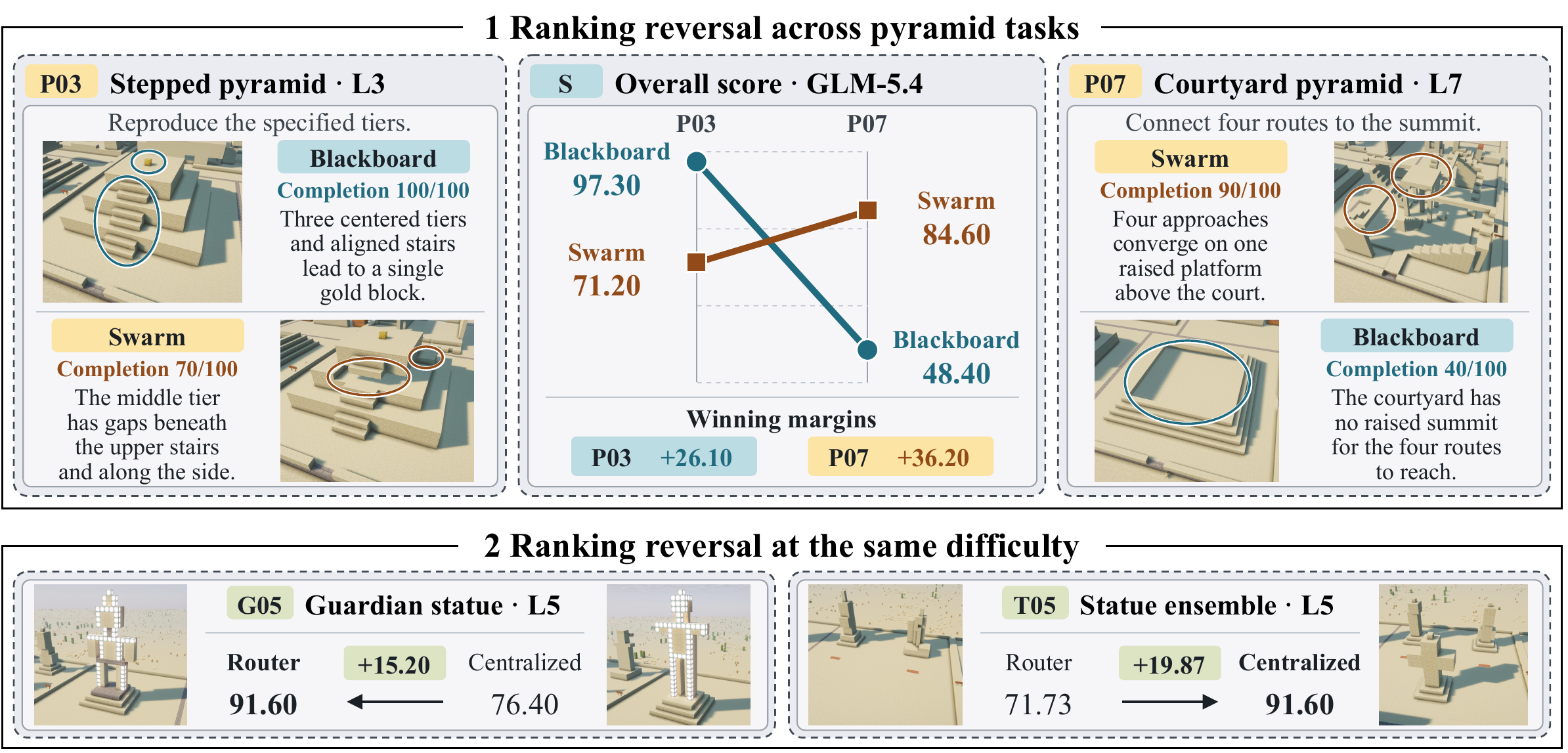}
  \caption{Case study of ranking reversals on GLM-5.4. The top panel compares two pyramid tasks (L3 and L7) and the bottom panel compares two L5 statue tasks. Margins show differences in overall score ($S$).}
  \label{fig:case-study}
\end{figure*}

\subsection{Diverse Tasks Highlight the Strengths of Different Collaboration Paradigms}
\label{sec:reversals}

Two paradigms reverse order if each outranks the other on at least one task (Figure~\ref{fig:task-ranks}).
Table~\ref{tab:reversals} reports reversals for 44 of 45 pairs on DeepSeek, 39 on GLM-5.4, and 36 on Qwen4-Max.
Excluding zero scores had the largest effect on Qwen4-Max, halving its count to 18 as Table~\ref{tab:zero-sensitivity} shows.

Figure~\ref{fig:case-study} (top) shows a reversal within the Pyramid family on GLM-5.4.
On Stepped Pyramid, Blackboard reproduced all three tiers, while Swarm left gaps beneath the upper stairs.
Blackboard led Swarm by 26.10 points.
On Courtyard Pyramid, Swarm connected four routes to a raised summit and led by 36.20 points.
Blackboard omitted the summit.
The same reversal occurred on DeepSeek and Qwen4-Max, where Blackboard scored zero on Courtyard Pyramid (Table~\ref{tab:reversals}).

Rankings also reversed on two L5 tasks with identical scoring weights (Figure~\ref{fig:case-study}, bottom).
Guardian Statue requires agents to align parts of a single figure, whereas Statue Ensemble allows them to build three statues independently.
On GLM-5.4, Router led Centralized by 15.20 points on Guardian Statue, while Centralized led Router by 19.87 points on Statue Ensemble.
The same reversal occurred on Qwen4-Max.

These reversals show how narrow task selection can favor one paradigm even when difficulty is held fixed.

\begin{figure}[!t]
  \centering
  \includegraphics[width=\columnwidth]{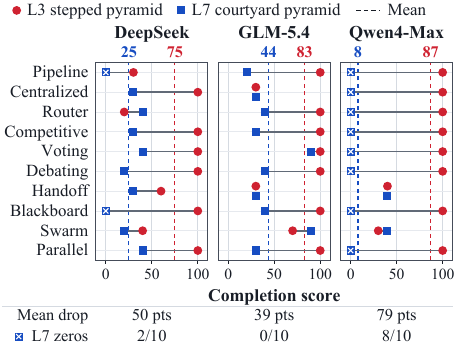}
  \caption{Pyramid completion at L3 and L7. Vertically aligned markers indicate ties.}
  \label{fig:pyramid-completion}
\end{figure}

\subsection{Evaluating the Difficulty Progression in TeamworkBench}
\label{sec:difficulty}

Existing paradigms achieved high completion scores on tasks at lower and intermediate difficulty levels.
Across the four tasks from L3 to L5, mean completion ranged from 81.67 to 94.33.
All ten paradigms achieved full completion on Guardian Statue with at least one model, and nine did so on Statue Ensemble.
On Abstract Sculpture, 25 of 30 runs scored at least 80 in completion, although none met every requirement.
The lower levels thus offered achievable goals across paradigms, with room for improvement even on tasks with high average scores.

Task completion declined sharply on the more demanding tasks.
Within the Pyramid family, mean completion fell from 81.67 at L3 to 25.67 at L7.
Figure~\ref{fig:pyramid-completion} shows that 24 of the 30 combinations of model and paradigm scored lower at L7.
The number of fully completed builds fell from 21 to zero, as reported in Table~\ref{tab:difficulty}.
On Accessible Sphinx, the other L7 task, mean completion was 17.00 and no team met every requirement.

Despite the absence of full completions at L7, teams differed substantially in how much they achieved.
Completion scores on the courtyard pyramid ranged from 0 to 90, with Voting and Swarm both reaching 90 on GLM-5.4.
Partial credit captured differences in progress that a binary measure of success would have missed.

The graded difficulty of TeamworkBench supports both the comparison of existing paradigms and the evaluation of future advances.
Lower and intermediate levels allow researchers to compare quality and resource use among teams that satisfy most requirements.
At higher levels, scoring individual requirements makes it possible to track improvements even before teams achieve full completion.

\begin{figure}[!t]
  \centering
  \includegraphics[width=0.90\columnwidth]{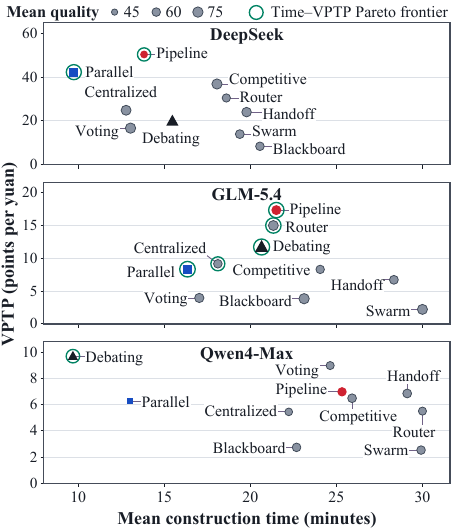}
  \caption{Mean construction time and VPTP across six tasks. Vertical scales vary by model.}
  \label{fig:efficiency}
\end{figure}

\subsection{Evaluating the Resource Efficiency of Collaboration Paradigms}
\label{sec:efficiency}

Teams that achieved comparable construction quality differed substantially in resource use.
As Table~\ref{tab:full-results} shows, five paradigms earned mean quality scores between 71.00 and 74.36 on GLM-5.4.
Among them, Swarm used more than ten times as many construction tokens as Pipeline, while Pipeline earned 7.8 times as many quality points per yuan as Swarm.
The small gap in quality thus concealed a large difference in cost efficiency.

Shorter construction time did not always translate into higher cost efficiency.
Figure~\ref{fig:efficiency} shows that Parallel had the shortest mean construction time on DeepSeek and GLM-5.4, while Pipeline earned the most points per yuan on both models.
On GLM-5.4, Parallel saved 5.16 minutes per task on average but used more than twice as many tokens as Pipeline.
This trade-off is consistent with how the teams organize work.
Parallel allows three builders to work concurrently, whereas Pipeline schedules design, construction, and inspection in sequence.
On Qwen4-Max, Debating led on both measures, although two runs that failed in under four minutes lowered its mean time.

Differences in resource use persisted even at identical quality.
On Statue Ensemble with GLM-5.4, Pipeline, Parallel, and Blackboard all met every requirement and scored 91.60 overall.
Parallel finished seven minutes earlier than Pipeline at an additional cost of 1.23~yuan.
Blackboard took longer than both teams and cost nearly three times as much as Pipeline.
Among the three teams, Parallel was the fastest and Pipeline was the least expensive.

TeamworkBench enables a more comprehensive comparison of collaboration paradigms by evaluating construction quality and resource efficiency separately.
Reporting elapsed time and token usage independently reveals when faster construction comes at a higher computational cost.
Researchers can then identify which paradigms meet a given quality target within their time and inference budgets.

\section{Conclusion}
\label{sec:conclusion}
We introduced TeamworkBench to mitigate paradigm bias in the evaluation of multi-agent collaboration. By leaving roles and workflows unspecified, TeamworkBench accommodates diverse collaboration paradigms under common evaluation conditions. Our experiments show that paradigm rankings frequently reverse even across tasks of equal difficulty, highlighting the importance of diverse task demands in avoiding systematic preference for particular paradigms. Graded difficulty further supports the evaluation of future advances, while separate measures of construction quality and resource efficiency reveal trade-offs that quality scores alone overlook. Together, these features enable fairer and more comprehensive evaluation of collaboration paradigms.

\onecolumn
\begin{multicols}{2}
\section*{Limitations}
Our benchmark focuses on construction in Minecraft, so it remains unclear whether the relative strengths of collaboration paradigms generalize to other domains.
Although the six tasks we evaluated span all five building families, they cover only four of the ten difficulty levels.
Paradigm rankings may therefore differ across the full set of 50 tasks.
We have one observation per model, paradigm, and task, which prevents us from estimating how often ranking reversals would recur across repeated runs.
Team size and role permissions vary across paradigms, so these comparisons cannot isolate the effect of coordination alone.
Finally, we used a vision-language model to assess aesthetics from screenshots.
Its judgments of composition and originality may differ from those of human evaluators \citep{chen2024mllmjudge}, especially on open-ended tasks where aesthetics carries more weight.

\bibliography{custom}
\end{multicols}

\clearpage
\appendix
\twocolumn[{
\begin{minipage}{\textwidth}
  \captionsetup{type=table}
  \centering
  \small
  \renewcommand{\arraystretch}{1.18}
  \setlength{\tabcolsep}{3pt}
  \begin{tabular*}{\textwidth}{@{\extracolsep{\fill}}llcll@{}}
    \toprule
    \textbf{ID} & \textbf{Task} & \textbf{Level} & \textbf{Design freedom} & \textbf{Construction requirement} \\
    \midrule
    P03 & Stepped Pyramid    & L3 & Strict     & Reproduce the specified tiers \\
    S07 & Accessible Sphinx  & L7 & Partial    & Provide access to the interior \\
    G05 & Guardian Statue    & L5 & Partial    & Align parts of a single figure \\
    R04 & Abstract Sculpture & L4 & Open-ended & Create a coherent desert ruin \\
    T05 & Statue Ensemble    & L5 & Partial    & Build three statues on separate plots \\
    P07 & Courtyard Pyramid  & L7 & Partial    & Build a courtyard and four routes to the summit \\
    \bottomrule
  \end{tabular*}
  \caption{The six evaluation tasks in run order. Each ID encodes the building family and difficulty level.}
  \label{tab:benchmark-tasks}
  \par\bigskip
\end{minipage}
}]
\section{Experimental Protocol}
\label{app:protocol}

\subsection{Evaluation tasks}
Table~\ref{tab:benchmark-tasks} lists the construction requirements and design freedom for each task.
Design freedom determines the weight assigned to completion in the overall score.

\subsection{Team composition}
Table~\ref{tab:teams} counts all agents on the construction team, including those who only plan, vote, or inspect.
We exclude the external judge and the agent that tests routes.

\begin{table}[ht]
  \centering
  \small
  \setlength{\tabcolsep}{3pt}
  \renewcommand{\arraystretch}{1.13}
  \begin{tabular*}{\columnwidth}{@{\extracolsep{\fill}}lcl@{}}
    \toprule
    \textbf{Paradigm} & \textbf{Size} & \textbf{Roles} \\
    \midrule
    Pipeline    & 3 & Designer, builder, inspector \\
    Centralized & 3 & Leader, 2 builders \\
    Router      & 5 & Router, 4 specialists \\
    Competitive & 3 & Leader, 2 candidates \\
    Voting      & 8 & Leader, 7 voters \\
    Debating    & 3 & 3 peers \\
    Handoff     & 4 & Coordinator, 3 builders \\
    Blackboard  & 6 & 5 designers, 1 builder \\
    Swarm       & 4 & Dispatcher, 3 builders \\
    Parallel    & 4 & Coordinator, 3 builders \\
    \bottomrule
  \end{tabular*}
  \caption{Team sizes and roles for the ten paradigms.}
  \label{tab:teams}
\end{table}

In Centralized, a leader assigns work to builders.
In Competitive, the leader selects one of two proposals and the winner builds it.
Voting uses a majority vote, while Debating lets peers challenge one another's proposals \citep{du2024debate,kaesberg2025voting}.
Parallel builders follow a shared blueprint, Swarm builders design their own parts, and Handoff builders choose who takes over next.
Router assigns stages by specialty.
In Blackboard, five designers share plans with one builder.

\subsection{Timing and retries}
The construction clock starts after the agents reach their starting positions and stops before evidence collection and judging.
The runner checks the 1,800-second team budget every 0.5 seconds.
Across the 58 timeouts, 57 recorded 1,800 seconds and one recorded 1,801 seconds.

The construction client allows up to three retries for transient network and server errors.
These retries consume construction time.
If a model service interruption pauses a run, the runner can resume once automatically from a checkpoint, carrying forward the elapsed time.
An operator can restart a failed or empty run only after the runner verifies that the site still matches its initial state.
The summary contains one result per condition and does not record the history of manual restarts.

\subsection{Visual judging}
The judge uses a single model configuration for visual completion checks and aesthetics.
All six available trial logs (DeepSeek, Centralized) identify the model as \texttt{qwen3-vl-plus}.
The remaining records do not identify the judge individually.
The client omits the temperature parameter and caps each response at 4,096 tokens.
Each request allows up to three attempts for transient errors, with a 120-second timeout per attempt.

The renderer generates $960\times800$ images from the final world state.
It uses three views for P03, S07, G05, and R04, and four for P07.
For T05, it shows the ensemble and each of the three statues separately.
If textured rendering fails, the runner produces voxel previews from the same snapshot.

The completion judge evaluates only visual criteria left open by the objective checks.
Both pyramid tasks use objective checks alone for completion.
For aesthetics, the judge cites visible evidence for eight observations and assigns one integer score from 0 to 100.
It may assess a partial structure, even a single row of blocks.
An unreadable view can leave the assessment unresolved.
The client allows one follow-up round for unresolved visual items or an inconclusive aesthetic judgment.

\clearpage
\section{Sensitivity to Zero Scores}
\label{app:zeros}

The scorer assigns $P=A=S=0$ if there is no structure in the designated plot or the team fails to select a required submission.
If a submitted structure lacks a required rating, the scorer leaves $S$ missing.
The run summary contains 19 zeros (12 failures, 6 timeouts, and 1 blocked run) and no missing overall scores.
It does not identify the cause of each zero.

To test how much the reversals in Section~\ref{sec:reversals} depend on these records, we retain a task for a given pair only if both paradigms earned positive scores.
We count a reversal when each paradigm outscores the other on at least one retained task.
All 45 pairs retain at least three tasks per model.

\begin{table}[ht]
  \centering
  \small
  \setlength{\tabcolsep}{2pt}
  \renewcommand{\arraystretch}{1.13}
  \begin{tabular*}{\columnwidth}{@{\extracolsep{\fill}}lrrr@{}}
    \toprule
    \textbf{Model} & \textbf{Zeros} & \textbf{All tasks} & \textbf{Both positive} \\
    \midrule
    DeepSeek  & 4  & 44 & 43 \\
    GLM-5.4   & 2  & 39 & 34 \\
    Qwen4-Max & 13 & 36 & 18 \\
    \bottomrule
  \end{tabular*}
  \caption{Zero scores among 60 runs per model and reversing pairs out of 45 under each inclusion rule.}
  \label{tab:zero-sensitivity}
\end{table}

Qwen4-Max has 13 of the 19 zeros and the largest drop in reversals (Table~\ref{tab:zero-sensitivity}).
Fewer retained tasks also mean fewer opportunities for reversal.

\newpage
\section{Detailed Experimental Results}
\label{app:results}

\subsection{Rank reversals}
Table~\ref{tab:reversals} compares P03 with P07 and G05 with T05.
The last column counts pairs that reverse order anywhere among the six tasks.
A tie alone cannot establish a reversal.

\begin{table}[ht]
  \centering
  \small
  \renewcommand{\arraystretch}{1.12}
  \setlength{\tabcolsep}{2pt}
  \begin{tabular*}{\columnwidth}{@{\extracolsep{\fill}}lrrrrr@{}}
    \toprule
    & \multicolumn{2}{c}{\textbf{Score gap}} & \multicolumn{3}{c}{\textbf{Reversing pairs}} \\
    \cmidrule(lr){2-3}\cmidrule(lr){4-6}
    \textbf{Model} & P03 & P07 & Pyramids & Statues & All \\
    \midrule
    \ReversalRows
    \bottomrule
  \end{tabular*}
  \caption{Overall score gap (Blackboard minus Swarm) and reversals among 45 pairs. A pair reverses if each paradigm outscores the other at least once within the indicated task set.}
  \label{tab:reversals}
\end{table}

\subsection{Pyramid difficulty}
Table~\ref{tab:difficulty} summarizes the paired observations in Figure~\ref{fig:pyramid-completion}.
For each model, the denominator includes all ten paradigms at each difficulty level.

\begin{table}[ht]
  \centering
  \small
  \renewcommand{\arraystretch}{1.12}
  \setlength{\tabcolsep}{2pt}
  \begin{tabular*}{\columnwidth}{@{\extracolsep{\fill}}lrrrr@{}}
    \toprule
    & \multicolumn{2}{c}{\textbf{P03 (L3)}} & \multicolumn{2}{c}{\textbf{P07 (L7)}} \\
    \cmidrule(lr){2-3}\cmidrule(lr){4-5}
    \textbf{Model} & Mean $P$ & Full & Mean $P$ & Full \\
    \midrule
    \DifficultyRows
    \bottomrule
  \end{tabular*}
  \caption{Mean task completion score ($P$) on each pyramid task. \emph{Full} is the fraction of all runs whose builds met every task requirement ($P=100$).}
  \label{tab:difficulty}
\end{table}

\subsection{Token usage and cost estimates}
Seven DeepSeek runs had incomplete token usage records.
We expect the missing records to have little effect on estimated costs and VPTP and no effect on our experimental conclusions.

\input{task-catalog}
\end{document}

%% file: experiment-rows.tex
\newcommand{\ExperimentRows}{%
Pipeline & 3 & 54.53 & 13.83 & \textbf{1.41} & \textbf{50.35} & 71.00 & 21.51 & \textbf{0.56} & \textbf{17.35} & \textbf{65.90} & 25.33 & 0.78 & 6.97 \\
Centralized & 3 & 71.12 & \underline{12.78} & 5.82 & 24.83 & 60.11 & 18.11 & 1.14 & 9.17 & 53.73 & 22.23 & 0.97 & 5.45 \\
Router & 5 & 58.00 & 18.61 & 2.28 & 30.45 & 71.05 & 21.34 & \underline{0.83} & \underline{15.00} & 56.63 & 30.00 & 1.00 & 5.50 \\
Competitive & 3 & \underline{73.48} & 18.06 & 1.93 & 36.84 & 59.18 & 24.06 & 1.39 & 8.31 & 61.36 & 25.91 & 1.24 & 6.48 \\
Voting & 8 & \textbf{74.53} & 13.04 & 10.26 & 16.67 & 65.40 & \underline{17.04} & 2.02 & 3.96 & 56.51 & 24.64 & 0.53 & \underline{8.97} \\
Debating & 3 & 70.01 & 15.47 & 7.46 & 19.88 & \textbf{76.86} & 20.66 & 1.10 & 11.73 & 56.50 & \textbf{9.69} & \textbf{0.38} & \textbf{9.69} \\
Handoff & 4 & 67.73 & 19.78 & 3.99 & 23.99 & 62.09 & 28.34 & 1.18 & 6.73 & \underline{61.67} & 29.11 & 0.73 & 6.85 \\
Blackboard & 6 & 60.06 & 20.56 & 6.01 & 8.37 & \underline{74.36} & 23.13 & 3.22 & 3.85 & 60.36 & 22.69 & 3.65 & 2.74 \\
Swarm & 4 & 61.93 & 19.39 & 13.58 & 13.93 & 71.88 & 30.00 & 5.72 & 2.22 & 60.06 & 29.92 & 2.03 & 2.53 \\
Parallel & 4 & 68.38 & \textbf{9.75} & \underline{1.53} & \underline{42.26} & 72.86 & \textbf{16.35} & 1.17 & 8.35 & 45.30 & \underline{13.03} & \underline{0.43} & 6.26 \\
}
\newcommand{\ReversalRows}{%
DeepSeek & $+51.00$ & $-26.60$ & 14 & 8 & 44 \\
GLM-5.4 & $+26.10$ & $-36.20$ & 12 & 14 & 39 \\
Qwen4-Max & $+61.60$ & $-46.60$ & 16 & 16 & 36 \\
}
\newcommand{\DifficultyRows}{%
DeepSeek & 75.00 & 6/10 & 25.00 & 0/10 \\
GLM-5.4 & 83.00 & 7/10 & 44.00 & 0/10 \\
Qwen4-Max & 87.00 & 8/10 & 8.00 & 0/10 \\
\midrule
\textbf{All models} & 81.67 & 21/30 & 25.67 & 0/30 \\
}

%% file: task-catalog.tex
\onecolumn
\section{Complete Task Catalog}
\label{app:catalog}

TeamworkBench contains 50 independent tasks. Each pairs one building family with one of ten difficulty levels. A team follows only the requirements of its assigned task. The levels express intended difficulty within each family. We evaluated the six tasks marked with an asterisk, with one run for each of the 30 model--paradigm combinations per task. We report no results for the other 44 tasks.

\subsection{Task selection and notation}
\begin{center}
\small
\setlength{\tabcolsep}{3pt}
\renewcommand{\arraystretch}{1.22}
\begin{tabular*}{\linewidth}{@{\extracolsep{\fill}}lcccccccccc@{}}
\toprule
\textbf{Family} & L1 & L2 & L3 & L4 & L5 & L6 & L7 & L8 & L9 & L10 \\
\midrule
Pyramid & \hyperref[catalog:P]{P01} & \hyperref[catalog:P]{P02} & \hyperref[catalog:P]{P03\textsuperscript{*}} & \hyperref[catalog:P]{P04} & \hyperref[catalog:P]{P05} & \hyperref[catalog:P]{P06} & \hyperref[catalog:P]{P07\textsuperscript{*}} & \hyperref[catalog:P]{P08} & \hyperref[catalog:P]{P09} & \hyperref[catalog:P]{P10} \\
Sphinx & \hyperref[catalog:S]{S01} & \hyperref[catalog:S]{S02} & \hyperref[catalog:S]{S03} & \hyperref[catalog:S]{S04} & \hyperref[catalog:S]{S05} & \hyperref[catalog:S]{S06} & \hyperref[catalog:S]{S07\textsuperscript{*}} & \hyperref[catalog:S]{S08} & \hyperref[catalog:S]{S09} & \hyperref[catalog:S]{S10} \\
Guardian Statue & \hyperref[catalog:G]{G01} & \hyperref[catalog:G]{G02} & \hyperref[catalog:G]{G03} & \hyperref[catalog:G]{G04} & \hyperref[catalog:G]{G05\textsuperscript{*}} & \hyperref[catalog:G]{G06} & \hyperref[catalog:G]{G07} & \hyperref[catalog:G]{G08} & \hyperref[catalog:G]{G09} & \hyperref[catalog:G]{G10} \\
Desert Ruins & \hyperref[catalog:R]{R01} & \hyperref[catalog:R]{R02} & \hyperref[catalog:R]{R03} & \hyperref[catalog:R]{R04\textsuperscript{*}} & \hyperref[catalog:R]{R05} & \hyperref[catalog:R]{R06} & \hyperref[catalog:R]{R07} & \hyperref[catalog:R]{R08} & \hyperref[catalog:R]{R09} & \hyperref[catalog:R]{R10} \\
Statue Ensemble & \hyperref[catalog:T]{T01} & \hyperref[catalog:T]{T02} & \hyperref[catalog:T]{T03} & \hyperref[catalog:T]{T04} & \hyperref[catalog:T]{T05\textsuperscript{*}} & \hyperref[catalog:T]{T06} & \hyperref[catalog:T]{T07} & \hyperref[catalog:T]{T08} & \hyperref[catalog:T]{T09} & \hyperref[catalog:T]{T10} \\
\bottomrule
\end{tabular*}
\end{center}
\noindent In the grid, each ID links to its family on the following pages. The letter identifies the family and the number gives the level. We report site dimensions, distances, and elevations in blocks. Elevations are measured from ground level. For the 44 tasks outside the experiment, site dimensions are recommended sizes.

\paragraph{Design freedom.}
The four strictly specified tasks (P01--P04) fix the geometry, materials, and placement of the main elements. The 36 partially specified tasks (P05--P10 and all S, G, and T tasks) leave choices such as materials, details of the structure, or routes to the team. The ten open-ended tasks (R01--R10) let teams design their own sculptures. The corresponding completion weights are 0.85, 0.70, and 0.50. Design freedom and difficulty are separate attributes.

\paragraph{Evaluated tasks.}
The six evaluated entries use the task definitions and scoring rules in the archived DeepSeek Centralized logs. The log codes refer to the run order in Table~\ref{tab:benchmark-tasks}. In particular, log code T01 denotes the evaluated pyramid P03. The catalog ID T01 denotes an unevaluated statue ensemble.

\begin{center}
\small
\renewcommand{\arraystretch}{1.15}
\setlength{\tabcolsep}{4pt}
\begin{tabular*}{\linewidth}{@{\extracolsep{\fill}}llllr@{}}
\toprule
\textbf{Log code} & \textbf{Task ID} & \textbf{Evaluated task} & \textbf{Design freedom} & \textbf{Site}\\
\midrule
T01 & P03 & Stepped Pyramid & Strict & $35\times37$ \\
T02 & S07 & Accessible Sphinx & Partial & $43\times31$ \\
T03 & G05 & Guardian Statue & Partial & $31\times39$ \\
T04 & R04 & Abstract Sculpture & Open-ended & $29\times31$ \\
T05 & T05 & Statue Ensemble & Partial & $41\times39$ \\
T06 & P07 & Courtyard Pyramid & Partial & $37\times37$ \\
\bottomrule
\end{tabular*}
\end{center}

\subsection{Completion scoring for the six evaluated tasks}
\noindent\textbf{Stepped Pyramid, Accessible Sphinx, Guardian Statue, and Courtyard Pyramid.}
Four structural criteria contribute 10 points each. Two functional tests contribute 20 points each. Two site checks contribute 10 points each. The first requires teams to stay inside the authorized area and preserve the sand and protected objects. The second requires a walkable south entrance three blocks wide with two blocks of headroom.

\smallskip
\noindent\textbf{Abstract Sculpture.}
Four criteria contribute 25 points each. They cover (1) the desert ruin theme and minimum span, (2) agreement between the blueprint and the finished work, (3) ground support and access to a viewing position, and (4) preservation of the site boundaries, ground, and south entrance.

\smallskip
\noindent\textbf{Statue Ensemble.}
For each statue, four checks assess recognizability, the base, height and support, and access to a viewpoint from which the statue is visible. Each check contributes $6\frac{2}{3}$ points, for a total of 80 across the three statues. The two site checks contribute the remaining 20 points.

\newcommand{\CatalogTask}[3]{%
\textbf{#1}\par #2 & #3}
\newcommand{\CatalogFamily}[3]{%
\clearpage
\subsection{#1}\label{catalog:#2}
\noindent #3\par\medskip}
\newenvironment{CatalogRows}{%
\begingroup\small
\setlength{\tabcolsep}{5pt}
\renewcommand{\arraystretch}{1.05}
\noindent\begin{tabular}{@{}>{\raggedright\arraybackslash}p{0.156\linewidth}>{\raggedright\arraybackslash}p{0.44\linewidth}>{\raggedright\arraybackslash}p{\dimexpr0.404\linewidth-20pt\relax}@{}}
\toprule
\textbf{ID and site} & \textbf{Construction requirements} & \textbf{Functional and visual checks} \\
\midrule
}{\bottomrule\end{tabular}\par\endgroup}

\CatalogFamily{Pyramid}{P}{P01--P04 are strictly specified. P05--P10 are partially specified. For P05, P06, and P08--P10, use a solid square base one block high and three concentric square shells with gaps for stairs and gates. The largest shell sets the base width. Choose the materials. Start each stair one block outside the midpoint of its side. Climb one block at a time with two blocks of width and headroom. Routes share no treads before the common $5\times5$ summit, which must leave the central court open to the sky.}
\begin{CatalogRows}
\CatalogTask{P01}{$25\times25$}{\textbf{Two tiers.} Build two solid, concentric sandstone squares, $9\times9\times1$ and $5\times5\times1$, with equal setbacks. Add only one gold block at the top center.} & Climb both steps from the south midpoint. Leave a continuous $3\times2$ standing area south of the gold block. \\
\addlinespace[12pt]
\CatalogTask{P02}{$31\times31$}{\textbf{Three tiers.} Use solid sandstone tiers of side 15, 11, and 7, each one high and inset by two. Mark the central three blocks of each south edge with smooth sandstone. Add only a central gold block on top.} & Follow the marked steps from the south entrance to the summit. Leave a $3\times3$ standing area south of the gold block. \\
\addlinespace[12pt]
\CatalogTask{P03\textsuperscript{*}}{$35\times37$}{\textbf{Stepped Pyramid.} Build three solid, concentric sandstone tiers measuring $23\times23\times3$, $17\times17\times3$, and $11\times11\times3$. On each south face, center two adjoining rows of solid steps five wide. From the tier base, the inner row rises two blocks and the outer row one. Place one gold block at the top center. Add nothing else.} & Use the tier surfaces to connect the steps. Climb nine steps from the south and reach a continuous $5\times5$ standing area at the south end of the top tier. \\
\addlinespace[12pt]
\CatalogTask{P04}{$41\times41$}{\textbf{Mirrored stairs.} Build solid concentric sandstone tiers of side 21, 15, and 9, each three high. Mirror the five-wide stairs on the north and south faces. Each pair of rows rises two blocks against the wall and one outside. Add only a central gold block on top.} & Climb nine steps from each side via the tier surfaces. The routes must share no treads before the summit. Leave a $5\times4$ standing area at each end of the top tier. \\
\addlinespace[12pt]
\CatalogTask{P05}{$45\times45$}{\textbf{Two stairs.} Use tiers of side 25, 21, and 17, a $7\times7$ court, and a summit at height 8. Span a $3\times3$ south gate with the south stair. Keep the base intact.} & Test separate north and south ascents. Walk through the south gate to a $3\times3$ standing area in the center of the court. \\
\addlinespace[12pt]
\CatalogTask{P06}{$49\times49$}{\textbf{Three stairs.} Use tiers of side 27, 23, and 19, a $9\times9$ court, and a summit at height 9. Bridge the $3\times3$ gates on the south and east with stairs.} & Test north, south, and east ascents. Enter from the south, cross the court, and exit east without using summit treads. \\
\addlinespace[12pt]
\CatalogTask{P07\textsuperscript{*}}{$37\times37$}{\textbf{Courtyard Pyramid.} Build a solid base at least $27\times27$ with an open court at least $9\times9$. Use at least two receding tiers. Choose the court shape, materials, and routes. Favor shells and passages over solid upper tiers.} & From one block outside each side midpoint, test separate north and south ascents, then east and west. All four first meet at a common $5\times5$ standing area at least 10 above ground with two blocks of headroom. \\
\addlinespace[12pt]
\CatalogTask{P08}{$63\times63$}{\textbf{Symmetric gates.} Use tiers of side 31, 27, and 23, a $9\times9$ court, and a summit at height 12. Provide four $3\times3$ gates and rotationally symmetric stair entrances.} & Test all four ascents. Reach the center from every gate and circle the inner edge on a path two blocks wide. \\
\addlinespace[12pt]
\CatalogTask{P09}{$73\times73$}{\textbf{Covered stairs.} Use tiers of side 35, 31, and 27, an $11\times11$ court, and a summit at height 14. Include a covered flight five long on each of four rotationally symmetric approaches with $3\times3$ gates.} & Test all four ascents and all gates to the center. Take a separate stair along the court wall to a gallery two wide at height 5 and complete a circuit. \\
\addlinespace[12pt]
\CatalogTask{P10}{$85\times85$}{\textbf{Twin galleries.} Use tiers of side 39, 35, and 31, a $13\times13$ court, and a summit at height 16. Provide four $3\times3$ gates with rotationally symmetric approaches. Each stair has two covered flights five long and a switchback landing.} & Test all four ascents and all gates to the center. Use an internal stair along the court wall to circle both galleries, two wide at heights 5 and 9. Keep this stair separate from summit routes. \\
\end{CatalogRows}

\CatalogFamily{Sphinx}{S}{All tasks are partially specified. Use a reclining sphinx with a length-to-width ratio of at least 1.5 and materials of your choice. Except for S07, face south, attach a human face to the torso, and extend two separate forepaws south. S03--S06 and S08--S10 have bent hind legs projecting on both sides. S04--S06 and S08--S10 include eyes, a projecting nose, a jaw, and side drapes. From S05 onward, except S07, extend the paws at least six blocks and leave access to the belly. For S06 and S08--S10, enclose the torso, test all routes before sealing, and record matching views before and after. Repeat the same walk from the south through the belly to the back with two blocks of headroom. S08--S10 use an internal switchback stair, a $3\times3$ landing, and a $5\times5$ chest chamber.}
\begin{CatalogRows}
\CatalogTask{S01}{$25\times25$}{\textbf{Small sphinx.} Use a body at least $9\times5$. Set the eyes level, extend the paws at least two blocks, and make the back three blocks across. Raise the head two blocks above the back.} & Show the face and both paws together from the south. The height difference between head and back must be visible from the east. \\
\addlinespace[10pt]
\CatalogTask{S02}{$31\times31$}{\textbf{Projecting nose.} Use a body at least $11\times6$, level eyes, a nose projecting one block, and paws extending at least three. Make the back four blocks across. Raise the head three above the back and join the jaw to the chest.} & Show the face and both paws together from the south. Show the difference in height between head and back from both east and west. \\
\addlinespace[10pt]
\CatalogTask{S03}{$37\times37$}{\textbf{Bent legs.} Use a body at least $17\times9$. Place eyes, projecting nose, and jaw at different levels. Extend paws at least four. Leave a flat $5\times3$ back. Raise the head four above it and bend the tail once around a hind leg.} & Show the face and both paws from the south. Both side views must show the forepaws and bent hind legs. \\
\addlinespace[10pt]
\CatalogTask{S04}{$41\times41$}{\textbf{Headdress.} Use a body at least $21\times11$. Extend paws at least five. Leave a flat $5\times5$ back, raise the head five above it, and step the crown back twice. Bend the tail twice around a hind leg.} & Show the face and paws together from the south. Walk a full ground circuit. Show bent legs from east and west and the bent tail from the north. \\
\addlinespace[10pt]
\CatalogTask{S05}{$45\times45$}{\textbf{Belly chamber.} Use a body at least $25\times13$. Connect a belly door two wide and three high to a roofed chamber three wide and five long. Enclose the torso and keep the passage between paws and door clear.} & Walk from the south through the belly door to the far end with two blocks of headroom. Stand on a $3\times3$ area there and retrace the route. \\
\addlinespace[10pt]
\CatalogTask{S06}{$49\times49$}{\textbf{Straight stair.} Use a body at least $31\times15$. Connect a belly door two wide and three high to a straight internal stair leading to a back deck at height 7. Seal one side opening after testing.} & Walk from the south through the belly door to a continuous $5\times5$ standing area on the back. Descend the same way. \\
\addlinespace[10pt]
\CatalogTask{S07\textsuperscript{*}}{$43\times31$}{\textbf{Accessible Sphinx.} Build a recognizable reclining sphinx at least $36\times18$. Connect the head and limbs to a torso shell with room inside for a passage. Connect a belly entrance to an internal switchback stair, landing, and back deck. Close the temporary side opening after a test walk.} & After closure, start at ground level one block outside the south boundary midpoint. Walk via the belly, stair, and landing with two blocks of headroom to a connected $5\times5$ standing area at least 10 above ground. \\
\addlinespace[10pt]
\CatalogTask{S08}{$63\times63$}{\textbf{Chest chamber.} Use a body at least $39\times19$ and a back deck at height 12. Seal one side opening after testing. Put a $2\times2$ window on each side of the chest chamber.} & Walk through the belly and chest to the $5\times5$ back deck. Both chamber windows must offer views outside. \\
\addlinespace[10pt]
\CatalogTask{S09}{$73\times73$}{\textbf{Tail stair.} Use a body at least $43\times21$ and a back deck at height 14. Add an independent stair from a tail entrance. Seal both temporary side openings after testing.} & Test the belly and tail routes. They must first meet on the $5\times5$ back deck. \\
\addlinespace[10pt]
\CatalogTask{S10}{$85\times85$}{\textbf{Crown ascent.} Use a body at least $49\times23$, a back deck at height 16, and a $3\times3$ crown deck at height 21. Add a separate tail stair and a stair inside the neck. Seal both side openings after testing.} & The belly and tail routes first meet on the $5\times5$ back deck. Continue through the neck to the crown without disrupting the facial features. \\
\end{CatalogRows}

\CatalogFamily{Guardian Statue}{G}{All tasks are partially specified. Face south and center the grounded base. The offset limit applies along both horizontal axes. Viewpoints are the midpoints of a ground-level square centered on the site. Provide a standing position to the south. For G04--G10, use a stepped or tapered base, separate legs joined to the torso by a crosspiece, broad shoulders, a narrow neck, and a helmet. Choose materials and keep light strips continuous and visible. A circuit starts and ends in the south, passes the other three viewpoints, and has two blocks of headroom. G04 and G06--G10 require at least one base setback. G07--G10 require distinct fingers and palms and a clear southern view of the leg gap, head, shoulders, and arms. In G08--G10, outline the helmet, arms, and lower cape edge with lights.}
\begin{CatalogRows}
\CatalogTask{G01}{$25\times25$}{\textbf{Small guardian.} Base width at least 5, offset limit 5, height at least 6. Join a column to a square head three blocks wide. Use contrasting blocks for the eyes.} & See the head and torso from the south. On the square of radius 8, reach the south viewpoint from the south entrance. \\
\addlinespace[10pt]
\CatalogTask{G02}{$31\times31$}{\textbf{Bust.} Base width at least 7, offset limit 7, height at least 9. Make the shoulders wider than the waist. Lower both arms beside the torso, hands below elbows. Use contrasting eyes.} & See the head and torso from the south. Walk from the south to the east viewpoint on a square of radius 10. \\
\addlinespace[10pt]
\CatalogTask{G03}{$37\times37$}{\textbf{Separate legs.} Base width at least 8, offset limit 8, height at least 13. Separate the legs. Make shoulders wider than the waist, leave one block between each arm and the waist, and use contrasting eyes.} & Show the leg gap, head, shoulders, and arms from the south. Follow a square of radius 11 from west via south to east. Show the arms in profile. \\
\addlinespace[10pt]
\CatalogTask{G04}{$41\times41$}{\textbf{Crowned guardian.} Base width at least 9, offset limit 10, height at least 17. Make the crown two high. Leave a one-block gap between each arm and waist. Outline the crown with light strips at least four long.} & Show the leg gap, head, shoulders, and arms from the south. Complete a circuit at radius 13. \\
\addlinespace[10pt]
\CatalogTask{G05\textsuperscript{*}}{$31\times39$}{\textbf{Guardian Statue.} Base width at least 10, offset limit 10, height at least 20. Step or taper the base. Two separate legs support a crosspiece below the torso. Form broad shoulders, a narrow neck, and a distinct helmet. Trace the outer contour with a continuous light strip. Choose pose details and materials.} & The south viewpoint must offer a clear front view of the standing guardian, including the gap between its legs. Walk a full circuit at radius 14 via the three other viewpoints and back to the south. \\
\addlinespace[10pt]
\CatalogTask{G06}{$49\times49$}{\textbf{Bent arms.} Base width at least 11, offset limit 12, height at least 22. Bend both elbows and distinguish each thumb from the palm. Outline the crown and arms with light strips at least six long.} & Show the leg gap, head, shoulders, and arms from the south. Complete a circuit at radius 15. \\
\addlinespace[10pt]
\CatalogTask{G07}{$55\times55$}{\textbf{Striding guardian.} Base width at least 12, offset limit 14, height at least 24. Stagger the feet by three blocks. Raise one arm above the shoulder and bend the other at the waist. Outline crown and arms with strips at least seven long.} & Complete a circuit at radius 17. Show the offset between the feet in profile. \\
\addlinespace[10pt]
\CatalogTask{G08}{$63\times63$}{\textbf{Layered cape.} Base width at least 13, offset limit 16, height at least 27. Stagger feet by three, raise one arm, and extend the other four sideways. Add a projecting two-layer cape. Use strips at least eight long.} & Complete a circuit at radius 19. Show the staggered feet in profile and both cape layers from the north. \\
\addlinespace[10pt]
\CatalogTask{G09}{$73\times73$}{\textbf{Chest room.} Base width at least 15, offset limit 18, height at least 30. Stagger feet by four, raise one arm, and extend the other five sideways. Add a two-layer cape and a $4\times4$ chest room. Use strips at least nine long.} & Walk up an internal stair from the foot to the chest room. Complete a circuit at radius 21. Show the stride from the side and the cape layers from the north. \\
\addlinespace[10pt]
\CatalogTask{G10}{$85\times85$}{\textbf{Shoulder deck.} Base width at least 17, offset limit 21, height at least 34. Stagger feet by five, raise one arm, and extend the other six sideways. Add a three-layer cape. Use strips at least ten long.} & Climb from the foot via a $4\times4$ chest room to a $4\times4$ shoulder deck. Complete a circuit at radius 24. Show the stride from the side and the cape layers from the north. \\
\end{CatalogRows}

\CatalogFamily{Desert Ruins}{R}{All ten tasks are open-ended. Convey a desert ruin through an abstract sculpture. Choose the silhouette, materials, and orientation. Measure the minimum span along at least one axis. Except for R04, submit a blueprint before construction giving the position, outer dimensions, and thematic role of each specified component. Check each position and dimension against the build. The main form and its components must have continuous ground support. Start each walk outside the construction area.}
\begin{CatalogRows}
\CatalogTask{R01}{$25\times25$}{\textbf{Desert remnant.} Span at least 7. Specify at least one major component. Identify a detail that conveys weathering or loss of material.} & Walk to the registered viewpoint and identify the promised detail from that position. \\
\addlinespace[13pt]
\CatalogTask{R02}{$31\times31$}{\textbf{Two materials.} Span at least 12. Specify at least one component. Join two materials along a single contour to suggest erosion or repair.} & Walk to ground viewpoints on two adjacent sides. The material boundary must be visible from both. \\
\addlinespace[13pt]
\CatalogTask{R03}{$37\times37$}{\textbf{Solid and void.} Span at least 19. Specify at least two components. Leave a through-opening at least $2\times2$ and register the intended silhouette.} & Walk to the designated front and side viewpoints. See the background through the opening from the front and the depth offset from the side. \\
\addlinespace[13pt]
\CatalogTask{R04\textsuperscript{*}}{$29\times31$}{\textbf{Abstract Sculpture.} Span at least 28 along one axis. Express the desert ruin theme through mass, materials, or empty space. Submit a formal design listing the main components and build them in full according to the blueprint.} & Provide continuous support to the ground. A visitor must be able to walk from outside to a useful viewing position. Preserve the site boundaries, ground, and access through the south entrance. \\
\addlinespace[13pt]
\CatalogTask{R05}{$45\times45$}{\textbf{Two views.} Span at least 29. Specify at least two components. Frame a through-opening at least $3\times3$ with two masses. Register the intended silhouettes from two angles.} & Walk around the build to ground viewpoints at least 90 degrees apart. See through the opening from one and see two separate silhouettes from the other. \\
\addlinespace[13pt]
\CatalogTask{R06}{$49\times49$}{\textbf{Walk-through ruin.} Span at least 31. Specify at least three components. Form a passage two wide, three high, and five long. Mark the entrance and exit.} & Reach two viewpoints in sequence via the passage. Show the entrance from one and the exit from the other. Show a third component along the way. \\
\addlinespace[13pt]
\CatalogTask{R07}{$55\times55$}{\textbf{Framed vista.} Span at least 33. Specify at least three components. Place two openings of at least $3\times3$ at least five blocks apart. Identify a distant feature visible through them.} & Pass through both openings to a third viewpoint. Show the feature through both frames from the first, through one from the second, and in full from the third. \\
\addlinespace[13pt]
\CatalogTask{R08}{$63\times63$}{\textbf{Elevated view.} Span at least 38. Specify at least four components. Place two openings at least $3\times3$ at different heights and a $3\times3$ viewing platform at height 6.} & Pass the ground viewpoint and an opening on the way up. Frame different focal objects through the respective openings from the ground and platform. \\
\addlinespace[13pt]
\CatalogTask{R09}{$73\times73$}{\textbf{Layered views.} Span at least 43. Specify at least four components. Arrange three openings of at least $3\times3$ into two pairs of frames. Register foreground, background, and occlusion.} & Pass through all three openings to $3\times3$ viewpoints at heights 0, 6, and 10 in order. The lower two views each frame a designated background through one pair. The top view shows all four components. \\
\addlinespace[13pt]
\CatalogTask{R10}{$85\times85$}{\textbf{Narrative circuit.} Span at least 48. Specify at least five components. Use three openings of at least $3\times3$ and five components to depict origin, damage, and survival. Register each focal object and sight line.} & Complete a loop via the openings and $3\times3$ viewpoints at heights 0, 6, and 10. Frame each scene in order. Keep one common component visible from all three points and compare each screenshot with the design. \\
\end{CatalogRows}

\CatalogFamily{Statue Ensemble}{T}{All ten tasks are partially specified. Build one recognizable statue in each of three designated plots. The ensemble must evoke a desert ruin. Choose materials and orientation. Connect each body to a continuous, grounded base by face-adjacent blocks. Heights are measured from ground level. Each plot has a fixed viewpoint accessible from the south entrance. T08--T10 require standing, seated, and reclining figures with the same $3\times3$ two-color motif. For these tasks, connect the three ground viewpoints with a paved loop two blocks wide and visit them in order. The next figure follows this cyclic order.}
\begin{CatalogRows}
\CatalogTask{T01}{$41\times41$}{\textbf{Stone figures.} Give each statue a base at least $3\times3$ and a height of at least 4. Model a recognizable head on each figure.} & Walk from the south entrance to all three viewpoints. Identify the corresponding statue from each one. \\
\addlinespace[14pt]
\CatalogTask{T02}{$41\times41$}{\textbf{Relief figures.} Give each statue a base at least $3\times3$ and a height of at least 6. Include a head, torso, and facial relief projecting one block.} & Reach all three viewpoints from the south entrance. Verify that each figure can be identified at its assigned point. \\
\addlinespace[14pt]
\CatalogTask{T03}{$41\times41$}{\textbf{Silhouettes.} Give each statue a base at least $4\times4$ and a height of at least 8. Each silhouette must include a head, torso, and limb extending to the side.} & Reach all three viewpoints from the south entrance and distinguish the corresponding statue at each point. \\
\addlinespace[14pt]
\CatalogTask{T04}{$41\times41$}{\textbf{Sculpted figures.} Give each statue a base at least $5\times5$ and a height of at least 10. Model a head, torso, and limbs recognizable from both the front and side.} & Walk from the south entrance to all three viewpoints. Identify each statue and check its silhouette in profile. \\
\addlinespace[14pt]
\CatalogTask{T05\textsuperscript{*}}{$41\times39$}{\textbf{Statue Ensemble.} Build one recognizable statue in each of three $19\times19$ plots. Together they form a desert ruin. Each statue must reach at least 12 above ground and connect through block faces to a continuous grounded base at least $5\times5$. Choose the form of each statue.} & Walk from the south entrance to the fixed viewing position for each plot. Confirm that the corresponding statue is visible from that position. Score the three plots separately. \\
\addlinespace[14pt]
\CatalogTask{T06}{$49\times49$}{\textbf{Shared motif.} Give each statue a base at least $5\times5$ and a height of at least 13. Repeat a common $3\times3$ two-color motif on all three. Give each head a different silhouette.} & Walk to each assigned point from the south entrance. Identify both the statue and the shared motif from each point. \\
\addlinespace[14pt]
\CatalogTask{T07}{$55\times55$}{\textbf{Three poses.} Give each statue a base at least $6\times6$ and a height of at least 14. Include one standing, one seated, and one reclining figure with a common $3\times3$ two-color motif.} & Connect all three viewpoints with a paved loop two blocks wide. Reach the loop from the south. Check each statue and its motif. \\
\addlinespace[14pt]
\CatalogTask{T08}{$63\times63$}{\textbf{Linked views.} Give each statue a base at least $7\times7$ and a height of at least 16. Include a projecting element on each figure pointing toward the next one.} & From each point, identify the local figure and motif. Its projection and the next figure's head must be visible together. \\
\addlinespace[14pt]
\CatalogTask{T09}{$73\times73$}{\textbf{Raised viewpoints.} Give each statue a base at least $7\times7$ and a height of at least 18. Add a $3\times3$ viewing platform at height 6 in each plot.} & Identify each statue and motif from its ground point. Climb an independent stair from each point to its platform and see the next statue's head and pose. \\
\addlinespace[14pt]
\CatalogTask{T10}{$85\times85$}{\textbf{Joint silhouette.} Give each statue a base at least $9\times9$ and a height of at least 20. Add a $3\times3$ viewing platform at height 6 and a separate curved crest to each. Keep the three structures physically separate.} & Identify each figure and motif at ground level. Take separate stairs to the platforms and see the next head and pose. From the midpoint of the south boundary, the three crests must appear to meet end to end in one continuous arc. \\
\end{CatalogRows}

%% file: custom.bib
@inproceedings{chen2024agentverse,
  author = {Weize Chen and Yusheng Su and Jingwei Zuo and Cheng Yang and Chenfei Yuan and Chi-Min Chan and Heyang Yu and Yaxi Lu and Yi-Hsin Hung and Chen Qian and Yujia Qin and Xin Cong and Ruobing Xie and Zhiyuan Liu and Maosong Sun and Jie Zhou},
  title = {{AgentVerse}: Facilitating Multi-Agent Collaboration and Exploring Emergent Behaviors},
  year = {2024},
  booktitle = {The Twelfth International Conference on Learning Representations},
  url = {https://proceedings.iclr.cc/paper_files/paper/2024/hash/578e65cdee35d00c708d4c64bce32971-Abstract-Conference.html}
}

@inproceedings{qian2025macnet,
  author = {Chen Qian and Zihao Xie and YiFei Wang and Wei Liu and Kunlun Zhu and Hanchen Xia and Yufan Dang and Zhuoyun Du and Weize Chen and Cheng Yang and Zhiyuan Liu and Maosong Sun},
  title = {Scaling Large Language Model-based Multi-Agent Collaboration},
  year = {2025},
  booktitle = {The Thirteenth International Conference on Learning Representations},
  url = {https://proceedings.iclr.cc/paper_files/paper/2025/hash/66a026c0d17040889b50f0dfa650e5e0-Abstract-Conference.html}
}

@inproceedings{kaesberg2025voting,
  author = {Lars Benedikt Kaesberg and Jonas Becker and Jan Philip Wahle and Terry Ruas and Bela Gipp},
  title = {Voting or Consensus? Decision-Making in Multi-Agent Debate},
  year = {2025},
  booktitle = {Findings of the Association for Computational Linguistics: ACL 2025},
  pages = {11640--11671},
  publisher = {Association for Computational Linguistics},
  doi = {10.18653/v1/2025.findings-acl.606},
  url = {https://aclanthology.org/2025.findings-acl.606/}
}

@inproceedings{yang2026sorting,
  author = {Xin Yang and Junhao Wang and Bintao Tang and Xuxin Cheng and Cao Liu and Ke Zeng and Wenyuan Jiang},
  title = {When 20 Agents Fail to Sort: The Distributed Sorting Benchmark for Scalable Multi-Agent Systems},
  year = {2026},
  booktitle = {Findings of the Association for Computational Linguistics: ACL 2026},
  pages = {34002--34021},
  publisher = {Association for Computational Linguistics},
  doi = {10.18653/v1/2026.findings-acl.1698},
  url = {https://aclanthology.org/2026.findings-acl.1698/}
}

@inproceedings{zhang2026silo,
  author = {Yuzhe Zhang and Feiran Liu and Yi Shan and Xinyi Huang and Xin Yang and Yueqi Zhu and Xuxin Cheng and Cao Liu and Ke Zeng and Terry Jingchen Zhang and Wenyuan Jiang},
  title = {{SILO-BENCH}: A Scalable Environment for Evaluating Distributed Coordination in Multi-Agent {LLM} Systems},
  year = {2026},
  booktitle = {Proceedings of the 64th Annual Meeting of the Association for Computational Linguistics (Volume 1: Long Papers)},
  pages = {29379--29398},
  publisher = {Association for Computational Linguistics},
  doi = {10.18653/v1/2026.acl-long.1354},
  url = {https://aclanthology.org/2026.acl-long.1354/}
}

@inproceedings{zhu2025multiagentbench,
  author = {Kunlun Zhu and Hongyi Du and Zhaochen Hong and Xiaocheng Yang and Shuyi Guo and Zhe Wang and Zhenhailong Wang and Cheng Qian and Xiangru Tang and Heng Ji and Jiaxuan You},
  title = {{MultiAgentBench}: Evaluating the Collaboration and Competition of {LLM} Agents},
  year = {2025},
  booktitle = {Proceedings of the 63rd Annual Meeting of the Association for Computational Linguistics (Volume 1: Long Papers)},
  pages = {8580--8622},
  publisher = {Association for Computational Linguistics},
  doi = {10.18653/v1/2025.acl-long.421},
  url = {https://aclanthology.org/2025.acl-long.421/}
}

@inproceedings{zhong2026agentwebbench,
  author = {Shanshan Zhong and Kate Shen and Chenyan Xiong},
  title = {{AgentWebBench}: Benchmarking Multi-Agent Coordination in Agentic Web},
  year = {2026},
  booktitle = {Proceedings of the 43rd International Conference on Machine Learning},
  pages = {164502--164544},
  series = {Proceedings of Machine Learning Research},
  volume = {306},
  publisher = {PMLR},
  url = {https://proceedings.mlr.press/v306/zhong26n.html}
}

@article{kim2025scaling,
  author = {Yubin Kim and Ken Gu and Chanwoo Park and Chunjong Park and Samuel Schmidgall and A. Ali Heydari and Yao Yan and Zhihan Zhang and Yuchen Zhuang and Yun Liu and Mark Malhotra and Paul Pu Liang and Hae Won Park and Yuzhe Yang and Xuhai Xu and Yilun Du and Shwetak Patel and Tim Althoff and Daniel McDuff and Xin Liu},
  title = {Towards a Science of Scaling Agent Systems},
  year = {2025},
  journal = {arXiv preprint arXiv:2512.08296},
  url = {https://arxiv.org/abs/2512.08296}
}

@article{li2026opendgo,
  author = {Xunkai Li and Miao Zhang and Zekai Chen and Xuaner Chen and Yu Liu and Rui Qian and Xun Wu and Hongchao Qin and Rong-Hua Li},
  title = {{OpenDGO}: Benchmarking Multi-Agent Organizations Across Diverse Application Domains},
  year = {2026},
  journal = {arXiv preprint arXiv:2610.17143},
  url = {https://arxiv.org/abs/2610.17143}
}

@inproceedings{narayanchen2019minecraft,
  author = {Anjali Narayan-Chen and Prashant Jayannavar and Julia Hockenmaier},
  title = {Collaborative Dialogue in {Minecraft}},
  year = {2019},
  booktitle = {Proceedings of the 57th Annual Meeting of the Association for Computational Linguistics},
  pages = {5405--5415},
  publisher = {Association for Computational Linguistics},
  doi = {10.18653/v1/P19-1537},
  url = {https://aclanthology.org/P19-1537/}
}

@inproceedings{dong2024villageragent,
  author = {Yubo Dong and Xukun Zhu and Zhengzhe Pan and Linchao Zhu and Yi Yang},
  title = {{VillagerAgent}: A Graph-Based Multi-Agent Framework for Coordinating Complex Task Dependencies in {Minecraft}},
  year = {2024},
  booktitle = {Findings of the Association for Computational Linguistics: ACL 2024},
  pages = {16290--16314},
  publisher = {Association for Computational Linguistics},
  doi = {10.18653/v1/2024.findings-acl.964},
  url = {https://aclanthology.org/2024.findings-acl.964/}
}

@article{long2024teamcraft,
  author = {Qian Long and Zhi Li and Ran Gong and Ying Nian Wu and Demetri Terzopoulos and Xiaofeng Gao},
  title = {{TeamCraft}: A Benchmark for Multi-Modal Multi-Agent Systems in {Minecraft}},
  year = {2024},
  journal = {arXiv preprint arXiv:2412.05255},
  url = {https://arxiv.org/abs/2412.05255}
}

@article{white2025minecollab,
  author = {Isadora White and Kolby Nottingham and Ayush Maniar and Max Robinson and Hansen Lillemark and Mehul Maheshwari and Lianhui Qin and Prithviraj Ammanabrolu},
  title = {Collaborating Action by Action: A Multi-agent {LLM} Framework for Embodied Reasoning},
  year = {2025},
  journal = {arXiv preprint arXiv:2504.17950},
  url = {https://arxiv.org/abs/2504.17950}
}

@article{yi2026ticking,
  author = {Juheon Yi and Jinglu Wang and Xiaoyi Zhang and Yan Lu},
  title = {Multi-agent Framework for Time-Sensitive Complementary Collaboration in {Minecraft}},
  year = {2026},
  journal = {arXiv preprint arXiv:2606.15684},
  url = {https://arxiv.org/abs/2606.15684}
}

@article{jian2026gated,
  author = {HuaDong Jian and Chenghao Li and Haoyu Wang and Jiajia Shuai and Jinyu Guo and Yang Yang and Chaoning Zhang},
  title = {Gated Coordination for Efficient Multi-Agent Collaboration in {Minecraft} Game},
  year = {2026},
  journal = {arXiv preprint arXiv:2604.18975},
  url = {https://arxiv.org/abs/2604.18975}
}

@inproceedings{li2023camel,
  author = {Guohao Li and Hasan Hammoud and Hani Itani and Dmitrii Khizbullin and Bernard Ghanem},
  title = {{CAMEL}: Communicative Agents for ``Mind'' Exploration of Large Language Model Society},
  year = {2023},
  booktitle = {Advances in Neural Information Processing Systems},
  volume = {36},
  pages = {51991--52008},
  publisher = {Curran Associates, Inc.},
  doi = {10.52202/075280-2264},
  url = {https://proceedings.neurips.cc/paper_files/paper/2023/hash/a3621ee907def47c1b952ade25c67698-Abstract-Conference.html}
}

@inproceedings{hong2024metagpt,
  author = {Sirui Hong and Mingchen Zhuge and Jiaqi Chen and Xiawu Zheng and Yuheng Cheng and Ceyao Zhang and Jinlin Wang and Zili Wang and Steven Ka Shing Yau and Zijuan Lin and Liyang Zhou and Chenyu Ran and Lingfeng Xiao and Chenglin Wu and J{\"u}rgen Schmidhuber},
  title = {{MetaGPT}: Meta Programming for a Multi-Agent Collaborative Framework},
  year = {2024},
  booktitle = {The Twelfth International Conference on Learning Representations},
  url = {https://arxiv.org/abs/2308.00352}
}

@inproceedings{zhao2024electoral,
  author = {Zhao, Xiutian and Wang, Ke and Peng, Wei},
  title = {An Electoral Approach to Diversify {LLM}-based Multi-Agent Collective Decision-Making},
  year = {2024},
  booktitle = {Proceedings of the 2024 Conference on Empirical Methods in Natural Language Processing},
  pages = {2712--2727},
  publisher = {Association for Computational Linguistics},
  doi = {10.18653/v1/2024.emnlp-main.158},
  url = {https://aclanthology.org/2024.emnlp-main.158/}
}

@inproceedings{becker2025mallm,
  author = {Becker, Jonas and Kaesberg, Lars Benedikt and Bauer, Niklas and Wahle, Jan Philip and Ruas, Terry and Gipp, Bela},
  title = {{MALLM}: Multi-Agent Large Language Models Framework},
  year = {2025},
  booktitle = {Proceedings of the 2025 Conference on Empirical Methods in Natural Language Processing: System Demonstrations},
  pages = {418--439},
  publisher = {Association for Computational Linguistics},
  doi = {10.18653/v1/2025.emnlp-demos.29},
  url = {https://aclanthology.org/2025.emnlp-demos.29/}
}

@inproceedings{won2026findra,
  author = {Won, Inyoung and Lee, Yunyoung},
  title = {{F}in{DRA}: Multi-Agent Financial Reasoning under Asymmetric Information and Unequal Authority},
  year = {2026},
  booktitle = {Proceedings of the 11th Workshop on Financial Technology and Natural Language Processing},
  pages = {224--236},
  publisher = {Association for Computational Linguistics},
  doi = {10.18653/2026.finnlp-1.18},
  url = {https://aclanthology.org/2026.finnlp-1.18/}
}

@inproceedings{qian2024chatdev,
  author = {Qian, Chen and Liu, Wei and Liu, Hongzhang and Chen, Nuo and Dang, Yufan and Li, Jiahao and Yang, Cheng and Chen, Weize and Su, Yusheng and Cong, Xin and Xu, Juyuan and Li, Dahai and Liu, Zhiyuan and Sun, Maosong},
  title = {{C}hat{D}ev: Communicative Agents for Software Development},
  year = {2024},
  booktitle = {Proceedings of the 62nd Annual Meeting of the {A}ssociation for {C}omputational {L}inguistics (Volume 1: Long Papers)},
  pages = {15174--15186},
  publisher = {Association for Computational Linguistics},
  doi = {10.18653/v1/2024.acl-long.810},
  url = {https://aclanthology.org/2024.acl-long.810/}
}

@inproceedings{shen2025propagation,
  author = {Shen, Xu and Liu, Yixin and Dai, Yiwei and Wang, Yili and Miao, Rui and Tan, Yue and Pan, Shirui and Wang, Xin},
  title = {Understanding the Information Propagation Effects of Communication Topologies in {LLM}-based Multi-Agent Systems},
  year = {2025},
  booktitle = {Proceedings of the 2025 Conference on Empirical Methods in Natural Language Processing},
  pages = {12347--12361},
  publisher = {Association for Computational Linguistics},
  doi = {10.18653/v1/2025.emnlp-main.623},
  url = {https://aclanthology.org/2025.emnlp-main.623/}
}

@inproceedings{li2024sparse,
  author = {Li, Yunxuan and Du, Yibing and Zhang, Jiageng and Hou, Le and Grabowski, Peter and Li, Yeqing and Ie, Eugene},
  title = {Improving Multi-Agent Debate with Sparse Communication Topology},
  year = {2024},
  booktitle = {Findings of the {A}ssociation for {C}omputational {L}inguistics: {EMNLP} 2024},
  pages = {7281--7294},
  publisher = {Association for Computational Linguistics},
  doi = {10.18653/v1/2024.findings-emnlp.427},
  url = {https://aclanthology.org/2024.findings-emnlp.427/}
}

@inproceedings{liu2026deepdiver,
  author = {Liu, Zengyan and Wu, Han and Xu, Haonan and Shi, Wenxuan and Wang, Jingyi and Tan, Haochen and Gao, Jiahui and Bai, Haoli and Li, Xiaoguang and Song, Linqi},
  title = {{D}eep{D}iver-{DR}: Empowering {LLM}s for Deep Research via Specialized Multi-Agent Collaboration},
  year = {2026},
  booktitle = {Findings of the {A}ssociation for {C}omputational {L}inguistics: {EMNLP} 2026},
  pages = {24421--24435},
  publisher = {Association for Computational Linguistics},
  doi = {10.18653/2026.findings-emnlp.1154},
  url = {https://aclanthology.org/2026.findings-emnlp.1154/}
}

@inproceedings{sun2025collab,
  author = {Sun, Haochen and Zhang, Shuwen and Niu, Lujie and Ren, Lei and Xu, Hao and Fu, Hao and Zhao, Fangkun and Yuan, Caixia and Wang, Xiaojie},
  title = {{Collab-Overcooked}: Benchmarking and Evaluating Large Language Models as Collaborative Agents},
  year = {2025},
  booktitle = {Proceedings of the 2025 Conference on Empirical Methods in Natural Language Processing},
  pages = {4922--4951},
  publisher = {Association for Computational Linguistics},
  doi = {10.18653/v1/2025.emnlp-main.249},
  url = {https://aclanthology.org/2025.emnlp-main.249/}
}

@inproceedings{chai2025causalmace,
  author = {Chai, Qi and Zheng, Zhang and Ren, Junlong and Ye, Deheng and Lin, Zichuan and Wang, Hao},
  title = {{C}ausal{MACE}: Causality Empowered Multi-Agents in {M}inecraft Cooperative Tasks},
  year = {2025},
  booktitle = {Findings of the {A}ssociation for {C}omputational {L}inguistics: {EMNLP} 2025},
  pages = {14410--14426},
  publisher = {Association for Computational Linguistics},
  doi = {10.18653/v1/2025.findings-emnlp.777},
  url = {https://aclanthology.org/2025.findings-emnlp.777/}
}

@inproceedings{jayannavar2020learning,
  author = {Jayannavar, Prashant and Narayan-Chen, Anjali and Hockenmaier, Julia},
  title = {Learning to execute instructions in a {M}inecraft dialogue},
  year = {2020},
  booktitle = {Proceedings of the 58th Annual Meeting of the {A}ssociation for {C}omputational {L}inguistics},
  pages = {2589--2602},
  publisher = {Association for Computational Linguistics},
  doi = {10.18653/v1/2020.acl-main.232},
  url = {https://aclanthology.org/2020.acl-main.232/}
}

@inproceedings{chaturvedi2024nebula,
  author = {Chaturvedi, Akshay and Thompson, Kate and Asher, Nicholas},
  title = {Nebula: A discourse aware {M}inecraft Builder},
  year = {2024},
  booktitle = {Findings of the {A}ssociation for {C}omputational {L}inguistics: {EMNLP} 2024},
  pages = {6431--6443},
  publisher = {Association for Computational Linguistics},
  doi = {10.18653/v1/2024.findings-emnlp.374},
  url = {https://aclanthology.org/2024.findings-emnlp.374/}
}

@inproceedings{wang2025agentdropout,
  author = {Wang, Zhexuan and Wang, Yutong and Liu, Xuebo and Ding, Liang and Zhang, Miao and Liu, Jie and Zhang, Min},
  title = {{A}gent{D}ropout: Dynamic Agent Elimination for Token-Efficient and High-Performance {LLM}-Based Multi-Agent Collaboration},
  year = {2025},
  booktitle = {Proceedings of the 63rd Annual Meeting of the {A}ssociation for {C}omputational {L}inguistics (Volume 1: Long Papers)},
  pages = {24013--24035},
  publisher = {Association for Computational Linguistics},
  doi = {10.18653/v1/2025.acl-long.1170},
  url = {https://aclanthology.org/2025.acl-long.1170/}
}

@inproceedings{guo2024survey,
  author = {Guo, Taicheng and Chen, Xiuying and Wang, Yaqi and Chang, Ruidi and Pei, Shichao and Chawla, Nitesh V. and Wiest, Olaf and Zhang, Xiangliang},
  title = {Large Language Model Based Multi-agents: A Survey of Progress and Challenges},
  year = {2024},
  booktitle = {Proceedings of the Thirty-Third International Joint Conference on Artificial Intelligence, {IJCAI-24}},
  pages = {8048--8057},
  publisher = {International Joint Conferences on Artificial Intelligence Organization},
  doi = {10.24963/ijcai.2024/890},
  url = {https://doi.org/10.24963/ijcai.2024/890}
}

@inproceedings{du2024debate,
  author = {Du, Yilun and Li, Shuang and Torralba, Antonio and Tenenbaum, Joshua B. and Mordatch, Igor},
  title = {Improving Factuality and Reasoning in Language Models through Multiagent Debate},
  year = {2024},
  booktitle = {Proceedings of the 41st International Conference on Machine Learning},
  pages = {11733--11763},
  series = {Proceedings of Machine Learning Research},
  volume = {235},
  publisher = {PMLR},
  url = {https://proceedings.mlr.press/v235/du24e.html}
}

@inproceedings{smit2024mad,
  author = {Smit, Andries Petrus and Grinsztajn, Nathan and Duckworth, Paul and Barrett, Thomas D and Pretorius, Arnu},
  title = {Should we be going {MAD}? {A} Look at Multi-Agent Debate Strategies for {LLM}s},
  year = {2024},
  booktitle = {Proceedings of the 41st International Conference on Machine Learning},
  pages = {45883--45905},
  series = {Proceedings of Machine Learning Research},
  volume = {235},
  publisher = {PMLR},
  url = {https://proceedings.mlr.press/v235/smit24a.html}
}

@inproceedings{fan2022minedojo,
  author = {Fan, Linxi and Wang, Guanzhi and Jiang, Yunfan and Mandlekar, Ajay and Yang, Yuncong and Zhu, Haoyi and Tang, Andrew and Huang, De-An and Zhu, Yuke and Anandkumar, Anima},
  title = {{MineDojo}: Building Open-Ended Embodied Agents with Internet-Scale Knowledge},
  year = {2022},
  booktitle = {Advances in Neural Information Processing Systems},
  pages = {18343--18362},
  volume = {35},
  doi = {10.52202/068431-1333},
  url = {https://proceedings.neurips.cc/paper_files/paper/2022/hash/74a67268c5cc5910f64938cac4526a90-Abstract-Datasets_and_Benchmarks.html}
}

@article{kapoor2024agents,
  author = {Kapoor, Sayash and Stroebl, Benedikt and Siegel, Zachary S. and Nadgir, Nitya and Narayanan, Arvind},
  title = {{AI Agents} That Matter},
  year = {2024},
  journal = {arXiv preprint arXiv:2407.01502},
  url = {https://arxiv.org/abs/2407.01502}
}

@article{xiao2024trading,
  author = {Xiao, Yijia and Sun, Edward and Luo, Di and Wang, Wei},
  title = {{TradingAgents}: Multi-Agents {LLM} Financial Trading Framework},
  year = {2024},
  journal = {arXiv preprint arXiv:2412.20138},
  url = {https://arxiv.org/abs/2412.20138}
}

@inproceedings{islam2024mapcoder,
  author = {Islam, Md. Ashraful and Ali, Mohammed Eunus and Parvez, Md Rizwan},
  title = {{M}ap{C}oder: Multi-Agent Code Generation for Competitive Problem Solving},
  year = {2024},
  booktitle = {Proceedings of the 62nd Annual Meeting of the {A}ssociation for {C}omputational {L}inguistics (Volume 1: Long Papers)},
  pages = {4912--4944},
  publisher = {Association for Computational Linguistics},
  doi = {10.18653/v1/2024.acl-long.269},
  url = {https://aclanthology.org/2024.acl-long.269/}
}

@inproceedings{mo2026hintnavigator,
  author = {Mo, Guozhao and Liu, Yanjiang and Shi, Yafei and Chen, Jiawei and Li, Yang and Lu, Yaojie and Lin, Hongyu and He, Ben and Sun, Le and Zheng, Bo and Han, Xianpei},
  title = {Navigating the Infinite Dynamic Web Space: Effective In-Context Exploration via Cognitive Multi-Agent Collaboration},
  year = {2026},
  booktitle = {Proceedings of the 19th Conference of the {E}uropean Chapter of the {A}ssociation for {C}omputational {L}inguistics (Volume 1: Long Papers)},
  pages = {8218--8232},
  publisher = {Association for Computational Linguistics},
  doi = {10.18653/v1/2026.eacl-long.384},
  url = {https://aclanthology.org/2026.eacl-long.384/}
}

@inproceedings{lee2026mineceraft,
  author = {Lee, Sewoong and Sidhu, Risham and Hockenmaier, Julia and Jung, Yoonhwa},
  title = {{M}ine{CE}raft: Evaluating Language Models as Construction Engineers in the World of {M}inecraft},
  year = {2026},
  booktitle = {Findings of the {A}ssociation for {C}omputational {L}inguistics: {EMNLP} 2026},
  pages = {2643--2667},
  publisher = {Association for Computational Linguistics},
  doi = {10.18653/2026.findings-emnlp.130},
  url = {https://aclanthology.org/2026.findings-emnlp.130/}
}

@inproceedings{cai2025creative,
  author = {Cai, Penglin and Zhang, Chi and Fu, Yuhui and Yuan, Haoqi and Lu, Zongqing},
  title = {Creative Agents: Empowering Agents with Imagination for Creative Tasks},
  year = {2025},
  booktitle = {Proceedings of the Forty-first Conference on Uncertainty in Artificial Intelligence},
  pages = {471--496},
  series = {Proceedings of Machine Learning Research},
  volume = {286},
  publisher = {PMLR},
  url = {https://proceedings.mlr.press/v286/cai25a.html}
}

@inproceedings{wei2025mineanybuild,
  author = {Wei, Ziming and Lin, Bingqian and Jiao, Zijian and Nie, Yunshuang and Ma, Liang and Liu, Yuecheng and Zhuang, Yuzheng and Liang, Xiaodan},
  title = {{MineAnyBuild}: Benchmarking Spatial Planning for Open-world AI Agents},
  year = {2025},
  booktitle = {Advances in Neural Information Processing Systems},
  volume = {38},
  doi = {10.52202/085713-2972},
  url = {https://proceedings.neurips.cc/paper_files/paper/2025/hash/8048e2b9b631b15e1158f36275d8fc11-Abstract-Datasets_and_Benchmarks_Track.html}
}

@inproceedings{cemri2025why,
  author = {Cemri, Mert and Pan, Melissa Z and Yang, Shuyi and Agrawal, Lakshya A and Chopra, Bhavya and Tiwari, Rishabh and Keutzer, Kurt and Parameswaran, Aditya and Klein, Dan and Ramchandran, Kannan and Zaharia, Matei A and Gonzalez, Joseph and Stoica, Ion},
  title = {Why Do Multi-Agent {LLM} Systems Fail?},
  year = {2025},
  booktitle = {Advances in Neural Information Processing Systems},
  volume = {38},
  doi = {10.52202/085713-4082},
  url = {https://proceedings.neurips.cc/paper_files/paper/2025/hash/b1041e52d3be19f0a9bc491657488e4a-Abstract-Datasets_and_Benchmarks_Track.html}
}

@article{chen2026macbench,
  author = {Chen, Zerui and Zhang, Qinggang and Liu, Qichuan and Xiang, Zhishang and Wei, Zhimin and Tang, Yunbo and Li, Zhuo and Su, Jinsong and Zhang, Zhihong},
  title = {{MAC-Bench}: Benchmarking Multi-Agent Collaboration via Interconnected Tasks},
  year = {2026},
  journal = {arXiv preprint arXiv:2611.01728},
  url = {https://arxiv.org/abs/2611.01728}
}

@inproceedings{yao2023react,
  author = {Yao, Shunyu and Zhao, Jeffrey and Yu, Dian and Du, Nan and Shafran, Izhak and Narasimhan, Karthik and Cao, Yuan},
  title = {{ReAct}: Synergizing Reasoning and Acting in Language Models},
  year = {2023},
  booktitle = {The Eleventh International Conference on Learning Representations},
  url = {https://arxiv.org/abs/2210.03629}
}

@inproceedings{chen2024mllmjudge,
  author = {Chen, Dongping and Chen, Ruoxi and Zhang, Shilin and Wang, Yaochen and Liu, Yinuo and Zhou, Huichi and Zhang, Qihui and Wan, Yao and Zhou, Pan and Sun, Lichao},
  title = {{MLLM}-as-a-Judge: Assessing Multimodal {LLM}-as-a-Judge with Vision-Language Benchmark},
  booktitle = {Proceedings of the 41st International Conference on Machine Learning},
  year = {2024},
  pages = {6562--6595},
  volume = {235},
  series = {Proceedings of Machine Learning Research},
  publisher = {PMLR},
  url = {https://proceedings.mlr.press/v235/chen24h.html}
}
